\documentclass[11pt]{article}
\usepackage[T1]{fontenc}
\usepackage[utf8]{inputenc}
\usepackage[textwidth=6.25in,textheight=9.2in]{geometry}
\usepackage[tt=false]{libertine}
\usepackage[scaled=0.92,varqu]{inconsolata}
\usepackage{amsmath,amsthm,mathtools}
\usepackage[libertine,vvarbb]{newtxmath}
\usepackage{microtype}
\usepackage{booktabs,array}
\usepackage{graphicx}
\usepackage{xcolor}
\usepackage{enumitem}
\usepackage{titlesec}
\usepackage[font=small,labelfont=bf,labelsep=period,skip=6pt]{caption}
\usepackage{float}
\usepackage{placeins}
\usepackage[numbers,sort&compress]{natbib}
\usepackage{algorithm}
\usepackage{algpseudocode}

\definecolor{ours}{HTML}{1B64BE}
\definecolor{ink}{HTML}{191919}
\definecolor{linkc}{HTML}{174E93}

\usepackage[colorlinks=true,linkcolor=linkc,citecolor=linkc,urlcolor=linkc]{hyperref}
\usepackage{cleveref}
\AddToHook{env/lemma/begin}{\crefalias{theorem}{lemma}}
\AddToHook{env/proposition/begin}{\crefalias{theorem}{proposition}}
\crefname{appendix}{Appendix}{Appendices}
\crefname{equation}{Equation}{Equations}

\titleformat{\section}{\Large\bfseries\color{ink}}{\thesection}{0.7em}{}
\titleformat{\subsection}{\large\bfseries\color{ink}}{\thesubsection}{0.6em}{}
\titleformat{\paragraph}[runin]{\normalsize\bfseries\color{ink}}{}{0pt}{}[.]
\titlespacing*{\section}{0pt}{2.2ex plus .6ex minus .2ex}{1.1ex plus .2ex}
\titlespacing*{\subsection}{0pt}{1.9ex plus .5ex minus .2ex}{0.8ex plus .2ex}
\titlespacing*{\paragraph}{0pt}{1.3ex plus .4ex minus .2ex}{0.6em}
\setlist{leftmargin=1.4em,itemsep=0.25ex,topsep=0.5ex,parsep=0.2ex}

\newtheoremstyle{plainish}{1.1ex}{1.1ex}{\itshape}{}{\bfseries}{.}{0.5em}{}
\theoremstyle{plainish}
\newtheorem{theorem}{Theorem}
\newtheorem{proposition}[theorem]{Proposition}
\newtheorem{lemma}[theorem]{Lemma}

\newcommand{\E}{\mathbb{E}}
\newcommand{\Var}{\operatorname{Var}}
\newcommand{\Cov}{\operatorname{Cov}}
\newcommand{\cR}{\mathcal{R}}
\newcommand{\vbar}{\bar v}
\newcommand{\answer}[1]{\textbf{#1}}
\newcommand{\us}{\textmu s}
\newcommand{\roomfor}[1]{\par\begingroup\dimen0=#1\baselineskip\dimen2=\pagegoal\advance\dimen2-\pagetotal\ifdim\dimen0>\dimen2\ifdim\dimen2>0pt\vfil\break\fi\fi\endgroup}
\AddToHook{cmd/section/before}{\roomfor{8}}
\newcommand{\plotskip}{\par\vspace{-5pt}}
\newcommand{\qparagraph}[1]{\par\vspace{1.3ex plus .4ex minus .2ex}\noindent{\bfseries\color{ink}#1}\hspace{0.6em}}

\hypersetup{pdftitle={Skipped Tokens Are Not a Random Sample: A One-Token Correction for Sparse Attention},pdfauthor={Vahid Jebraeeli}}

\title{\vspace{-1.2em}\LARGE\bfseries Skipped Tokens Are Not a Random Sample:\\[2pt] A One-Token Correction for Sparse Attention}
\author{\large Vahid Jebraeeli}
\date{\normalsize December 2026}

\begin{document}
\maketitle

\begin{abstract}
\noindent Sparse attention makes long-context decoding faster: for every new token, each attention head reads only the few hundred tokens with the highest scores. The thousands of skipped tokens still hold attention weight, so recent methods replace them by one extra token, computed from simple statistics of the context. Most of these estimates overlook a selection bias. The skipped tokens are not a random sample of the context. They are what remains after its highest scores have been cut off, and the decoder knows where the cut is: at the score of the weakest token that it has just read. We model the scores by a Gaussian below this cut and obtain closed-form expressions for the weight and the value of the extra token; to our knowledge, the one for the value is new. This token needs no training and costs almost nothing. On long books, with four models of up to 8B parameters, 256 tokens plus this one are closer to dense attention than 1,024 tokens without it. Better selection does not replace it: even if exactly the strongest tokens are read, the model without this token is several times as far from dense attention as our method. In the same decoding time our method is also closer to dense attention than Quest, which reads whole pages of tokens; on scientific articles and source code the two are about level. The answers can improve as well: when Qwen3-4B has to learn a labeling task from 2,000 examples in its prompt, the extra token raises the accuracy from 67\% to 74\%, as high as with dense attention. The price is memory, for the search index that finds the individual tokens. And the method pays off only at long contexts: in our five settings, with 32,000 or 64,000 tokens and one sequence at a time, a decoding step is 1.1--1.7 times as fast as with dense attention.\par\vspace{5pt}
\noindent Code: \url{https://github.com/VahidJbrl/tail-token}
\end{abstract}

\section{Introduction}\label{sec:intro}

When a language model writes a new word, its attention layers compare that word with everything that came before. The longer the context, the more there is to read. On Qwen3-1.7B, attention takes 41\% of the time of a decoding step at 32,000 tokens of context, and 71\% at 128,000 tokens. (In larger models the share is smaller, 21\% on Qwen3-8B at 32,000 tokens.)\footnote{Measured with our own GPU programs (\Cref{sec:protocol}). Context lengths are rounded: 32,000 tokens stand for 32,768, 64,000 for 65,536, and so on.} \emph{Sparse attention} avoids most of this work. At every step, each attention head reads only the tokens with the highest scores, often a few hundred, and skips the others \citep{quest2024,loki2024,retroinfer2025}. To find them, it uses an \emph{index}, a search structure that is cheaper to read than the keys themselves.

Skipping is not free. We gave Qwen3-4B about 2,000 labeled questions and asked it to label a new one. With dense attention, which reads every token, it is right 73\% of the time. When every head reads only 256 selected tokens besides the most recent ones, this falls to 67\%. Another model was asked for four numbers that are hidden in a long text. With dense attention it finds all four. With 256 selected tokens it answers with the first sentence of \emph{Pride and Prejudice}, again and again (\Cref{fig:example}). The reason is simple. The softmax gives every token some weight, and thousands of small weights add up. On long books, the skipped tokens hold about 5\% of the attention weight of a head in the median, and in one case out of ten more than a quarter (Qwen3-1.7B, \Cref{tab:heads} in the appendix).

A natural remedy is to add back an estimate of what was skipped. This is easier than it sounds, because all skipped tokens together act on the output exactly like one single token with the right weight and the right value. Several recent methods therefore give each head one extra token, and compute its weight and its value from simple statistics of the context, such as means and covariances \citep{openattention2026,momentkv2026,treecode2026,retroinferv2,iceberg2026}. The skipped tokens themselves are never read, so the remedy costs very little. What remains is to get the weight and the value right.

\begin{figure}[t]
\centering
\includegraphics[width=\linewidth,alt={Diagram. A sparse attention head reads the first 4 tokens, the K best of the far tokens and the last 512 tokens. One tail token stands for all skipped tokens.}]{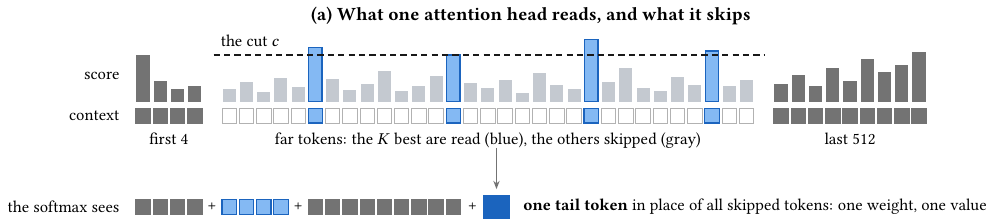}

\vspace{0.6em}
\includegraphics[scale=1,alt={Two plots of one real head. Left: how many far tokens have each score. The skipped tokens form a bell curve without its upper end; 31,740 tokens are skipped and 256 are read. Right: the attention weight of the same tokens. Our estimate is 0.85 times the true weight; the estimate that ignores the cut is 5.9 times the true weight.}]{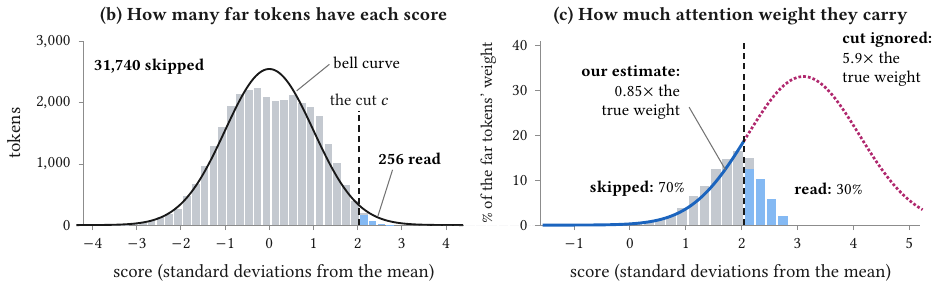}\plotskip
\caption{\textbf{Skipped tokens are not a random sample.} (a)~A sparse attention head always reads the first 4 and the last 512 tokens. Of the \emph{far tokens} in between it reads only the $K$ with the highest scores (blue) and skips the rest (gray). The cut $c$ is the score of the weakest token that was read. We replace all skipped tokens by one \emph{tail token}. (b)~The scores of one real head of Qwen3-1.7B, chosen by a fixed rule (\Cref{app:heads}). The skipped tokens are what is left of a bell curve when its upper end has been taken away. (c)~The attention weight of the same tokens, in percent of the weight of all far tokens. Our estimate uses the curve only up to the cut. If the cut is ignored, the curve goes on (dotted) over scores that no skipped token has. (Gray above the cut: a few strong tokens that were missed. \Cref{app:heads} shows eight more heads.)}
\label{fig:idea}
\end{figure}

\paragraph{The observation} Work on sparse attention mostly asks which tokens to read. We ask what the selection does to the others. The usual formulas for the extra token are made for a group from which nothing was taken away, for example a page of text that was skipped as a whole. We call this a \emph{complete group}. But when individual tokens are selected by their scores, the skipped tokens are not a complete group, and they are not a random sample of the context. A token is skipped \emph{because} its score is low.

An everyday example shows the problem, and also its solution. The ten tallest people leave a crowded room. The old average height is now too high for those who stay. But nobody has to be measured again. Heights follow a bell curve, so we can work out the new average if we know the average and the spread of the whole crowd, and the height of the \emph{shortest person who left}. Statisticians call this effect selection bias, and correcting for it is a classical topic; Heckman's correction in economics is the best-known example \citep{heckman1979}. In attention, the crowd is the context, a person's height is the score of a token, and the people who left are the tokens that were read. The height of the shortest person who left is the score of the weakest token that was read. The decoder already knows it.

With ten people one could also subtract their heights from the total. In attention this shortcut does not exist. We would need the sum of $e^{\text{score}}$ over the whole context, and this is exactly the computation that sparse attention wants to avoid. What comes for free is the mean and the spread of the scores, which follow from a few running sums (\Cref{sec:sums}).

\paragraph{The method} We correct both the weight and the value of the extra token for this selection. We describe the scores of a head by a bell curve (a Gaussian), cut the curve at the score of the weakest token that was read, and compute what lies below the cut. The result is one \emph{tail token} per head, with closed-form expressions for its weight and its value (\Cref{fig:idea}). It stands for the long tail of the ranking: all tokens after the $K$ best. (It does not stand for the upper tail of the bell curve; that is the part that was read.) The tail token needs no training. The decoder only keeps two small matrices of running sums for each key--value head. There is a reason why such a simple estimate can work: the tokens that are hard to summarize, the few with very high scores, are exactly the ones that were read.

\begin{figure}[t]
\begin{minipage}[c]{0.585\linewidth}
\includegraphics[scale=1,alt={Bar chart of the distance from dense attention, relative to 256 tokens with the tail token: 256 tokens 5.3 times, 512 tokens 3.3 times, 1,024 tokens 1.9 times, whole pages (Quest) 2.2 times.}]{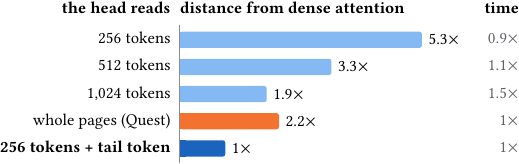}
\end{minipage}\hfill
\begin{minipage}[c]{0.395\linewidth}
\caption{\textbf{One computed token against 768 tokens that are read.} KL divergence from dense attention on long books, and time of one attention layer, both relative to our method. All methods also read the first 4 and the last 512 tokens; Quest reads as many pages as fit into our time. (Geometric means over the five settings of \Cref{sec:long}. With times measured on real keys, Quest is 2.0 times as far.)}
\label{fig:headline}
\end{minipage}
\end{figure}

\paragraph{What we find} We measure how far a sparse model is from the dense model by the KL divergence between their predictions of the next token; zero means identical.
\begin{itemize}
\item \textbf{One computed token is worth more than 768 tokens that are read} (\Cref{fig:headline}). On long books, 256 tokens plus the tail token are closer to dense attention than 1,024 tokens without it, in all five settings (four models, 32,000 or 64,000 tokens), and they take less time.
\item \textbf{A better index alone is not enough.} In an experiment we used a perfect index, one that finds exactly the 256 strongest tokens. Without a tail token, the model is then 6.4--8.3 times as far from dense attention as our method, and even farther than with our own index (two models, \Cref{fig:perfect}). Better formulas, in turn, would gain little: even with the exact weight and the exact value of all tokens below the cut, the distance would shrink by only 14\%. The rest comes from strong tokens that the index missed.
\item \textbf{Closer than the published formulas that ignore the cut.} The extra token of earlier methods is already better than dropping the skipped tokens. But on the same selected tokens, even the best of these formulas is 1.9--3.3 times as far from the dense model as ours (Qwen3-1.7B and 4B).
\item \textbf{Closer than Quest in the same time, on books.} Quest \citep{quest2024} reads whole pages of tokens. In the same decoding time it is 1.4--2.8 times as far from the dense model, depending on the model and on how the time is measured. On scientific articles and source code the two are about level: the KL divergence is slightly in our favor, the perplexity in favor of Quest.
\item \textbf{Better answers in many-shot classification.} In the labeling task above, the tail token brings the accuracy back to 74\%, as good as dense attention (73\%). Quest in the same time reaches 72\%. On the RULER benchmark, where most answers depend on a few tokens, the answers agree with those of dense attention more often. The accuracy rises on one of the two models and does not change measurably on the other.
\item \textbf{Faster than dense attention at long contexts.} The tail token itself takes 1--2\% of a decoding step. With the index, a whole step is 1.1--1.7 times as fast as with dense attention in the five settings, and 2.3 times at 128,000 tokens (Qwen3-1.7B, speed only).
\end{itemize}

\paragraph{What it cannot do} The method needs an index that finds individual tokens, and this index takes memory: between a quarter and the full size of the keys. Ours is also calibrated on four documents of the same kind of text. A strong token that the index misses stays lost. The clear results hold for long books; on articles and source code the method has no clear advantage. And sparse attention pays off only at long contexts. With one sequence at a time, our decoding step is slower than the dense one at 8,000 tokens, and faster from 16,000, 32,000 or 64,000 tokens on, depending on the model (\Cref{sec:cost}).

\paragraph{What is new} One half of the correction is not new: the formula for the weight is already in public code, TailM \citep{tailm2026}, together with factors that are fitted to each context. As far as we know, the formula for the value is new, and so is the use of both without any fitting. The value matters: once the weight is right, correcting the value reduces the distance to the dense model by a further factor of 2.2--4.7. TailM has to be fitted to each context for about half a minute, so the context must be known in advance. Without any fitting, our two formulas come almost as close to the dense model.

\section{What sparse attention skips}\label{sec:setting}

\paragraph{One head, one step} Consider one attention head that processes a new token. Its query $q$ is compared with the key $k_i$ of every earlier token $i$. The result is the score $s_i=q^\top k_i$; the scale factor of the softmax ($1/\sqrt d$ in most models, where $d$ is the dimension of a head) is already included in $q$. Dense attention gives token $i$ the weight $e^{s_i}$ (before normalization) and returns the weighted average of the values $v_i$.

Sparse attention divides the context into parts (\Cref{fig:idea}a). The first few tokens and the most recent $W$ tokens, the \emph{recent window}, are always read, because many heads rely on them \citep{streamingllm2023}. We call all tokens in between the \emph{far tokens}. The index looks for the $K$ far tokens with the highest scores, and these are read too. All other far tokens are \emph{skipped}. We always read the first 4 tokens and a window of $W=512$, and mostly $K=256$. If the skipped tokens are simply dropped, we call this \emph{plain top-$K$}.

\paragraph{One token can stand for all skipped ones} Let $Z_{\rm read}$ be the total weight of the tokens that are read, that is, the sum of their $e^{s_i}$, and let $a$ be their weighted average value. Let $Z_{\rm skip}$ and $b$ be the same two quantities for the skipped tokens. The dense output is then
\begin{equation}\label{eq:dense}
o=\frac{Z_{\rm read}\,a+Z_{\rm skip}\,b}{Z_{\rm read}+Z_{\rm skip}} .
\end{equation}
This is a softmax over the tokens that were read plus \emph{one} more token with weight $Z_{\rm skip}$ and value $b$. Nothing is lost by merging the skipped tokens into one, as long as its weight and its value are right.

Plain top-$K$ sets $Z_{\rm skip}=0$ and returns $a$. Its error is
\begin{equation}\label{eq:drop}
a-o=\tau\,(a-b),\qquad \tau=\frac{Z_{\rm skip}}{Z_{\rm read}+Z_{\rm skip}} .
\end{equation}
The error is large when the skipped tokens hold a large share $\tau$ of the weight, and when their average value differs from that of the tokens that were read.

\begin{table}[t]
\centering\small
\begin{tabular}{@{}llll@{}}
\toprule
method & weight of the extra token & its value & how the weight is limited \\
\midrule
textbook formula & $n'e^{\mu'+\sigma'^2/2}$ & $\vbar'+\kappa'$ & not limited \\
\addlinespace[2pt]
SparQ \citep{sparq2024} & sum of rough scores $e^{\hat s_i}$ & $\vbar$ & a rough score of every token \\
OpenAttention \citep{openattention2026} & $n'e^{\mu'}$ & $\vbar'$ & variance left out \\
MomentKV \citep{momentkv2026} & $n'e^{\mu'}$ & $\vbar'+\kappa'$ & variance left out \\
Treecode Attention \citep{treecode2026} & $n'e^{\mu'+\min(\sigma'^2/2,\,1.5)}$ & $\vbar'+\kappa'$ & a cap \\
RetroInferV2 \citep{retroinferv2} & $n'e^{\mu'}(1+\sigma'^2/2)$ & $\vbar'$ & $1+\sigma'^2/2$ in place of $e^{\sigma'^2/2}$ \\
Iceberg \citep{iceberg2026} & $n'e^{\mu'+\hat\sigma^2/2}$, fitted $\hat\sigma^2$ & $\vbar'$ & a constant fitted for each head \\
TailM \citep{tailm2026} (public code) & \Cref{eq:mass}, times a fitted factor & a fitted map & the cut, and a fit per context \\
\addlinespace[2pt]
\textbf{tail token (ours)} & \Cref{eq:mass} & \Cref{eq:value} & the cut \\
\bottomrule
\end{tabular}
\caption{\textbf{How the weight and the value of the extra token are estimated.} The textbook formula is meant for a complete group. A prime means that a number describes the skipped tokens only: their number $n'$, the mean $\mu'$ and the variance $\sigma'^2$ of their scores, their mean value $\vbar'$, and the covariance $\kappa'$ between their values and scores. $\vbar$: mean value of all far tokens (in SparQ, of the whole context); $\hat s_i$: rough score of token $i$; $\hat\sigma^2$: a fitted variance.}
\label{tab:formulas}
\end{table}

\paragraph{How others estimate it} The skipped tokens are never read, so $Z_{\rm skip}$ and $b$ have to be estimated. Nearly all methods in \Cref{tab:formulas} do this with sums that are kept while the text is processed. From them one gets the number $n'$ of skipped tokens, the mean $\mu'$ and the variance $\sigma'^2$ of their scores, their mean value $\vbar'$, and the covariance $\kappa'$ between their values and scores. (A prime always means: computed over the skipped tokens only. The same letters without a prime will stand for all far tokens, whose number is $n_F$.) For a large complete group of tokens whose scores follow a bell curve, the textbook estimate is the weight $n'e^{\mu'+\sigma'^2/2}$ and the value $\vbar'+\kappa'$. After a selection by score, however, this weight comes out far too large. The published methods limit it in different ways: they leave the variance out, cap it, keep only the first terms of its exponential, or fit a constant. The next section shows where the error comes from, and removes most of it.

\section{The tail token}\label{sec:method}

\subsection{Skipped tokens are a truncated sample}

Look at what the index leaves behind. For the moment we assume a perfect index, which finds exactly the $K$ highest scores; \Cref{sec:split} drops this assumption. Then every token that remains scores lower than the weakest token that was read. We call the score of this weakest token the \emph{cut} $c$.

\roomfor{7}
\begin{lemma}[What top-$K$ leaves behind]\label{lem:selection}
Let the pairs $(s_i,v_i)$ of score and value be independent draws from one distribution in which the score is continuous. Read the $K$ pairs with the highest scores, and let $c$ be the lowest score among them. Given the pairs that were read, the skipped pairs are independent draws from the same distribution, conditioned on $s<c$.
\end{lemma}

The cut is all that the selection tells us about the skipped tokens, and it is free: the decoder has just computed the scores of the tokens that it read, and $c$ is the smallest of them. Real tokens are of course not independent draws; \Cref{sec:fit} tests the estimates that follow from the lemma on real heads.

\subsection{The weight and the value below the cut}\label{sec:closed}

We describe the scores of all far tokens (not only the skipped ones, see \Cref{sec:sums}), for one head and one query, by a bell curve, that is, a Gaussian with mean $\mu$ and variance $\sigma^2$. For the values we need less. We only assume that the average value is a linear function of the score, $\E[v\mid s]=\vbar+(\kappa/\sigma^2)(s-\mu)$, where $\vbar$ is the mean value of the far tokens and $\kappa$ the covariance between their values and their scores.

\begin{figure}[t]
\centering
\includegraphics[scale=1,alt={Two plots over the score. Top: the bell curve of the scores and the same curve moved to the right by the variance; the part of the moved curve below the cut is blue. Bottom: the straight line of the average value, read at the center of the blue part.}]{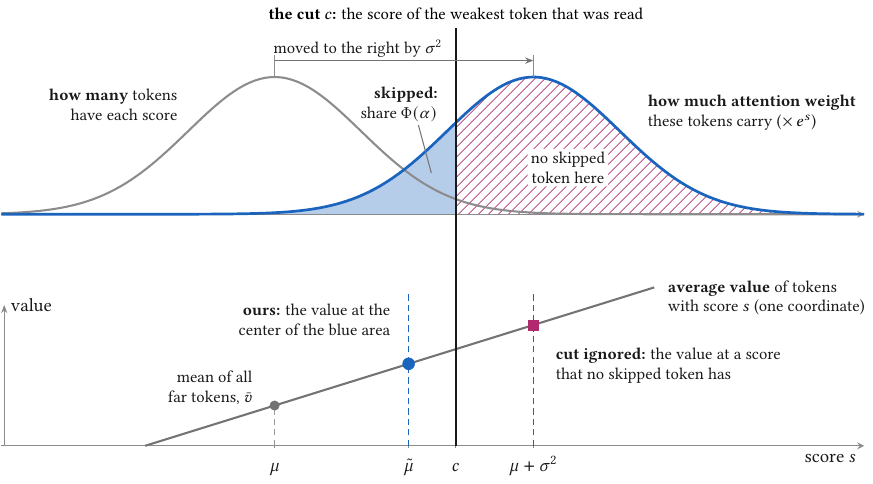}\plotskip
\caption{\textbf{One cut corrects both the weight and the value.} Top: multiplying a bell curve by $e^{s}$ gives a bell curve of the same width, moved to the right by $\sigma^2$ (here both are drawn with the same height). The moved curve shows where the attention weight lies. The skipped tokens lie below the cut (blue). The \emph{area} of the blue part, a share $\Phi(\alpha)$ of the whole (\Cref{thm:closed}), gives the weight of the tail token. Bottom: its \emph{center} $\tilde\mu$ gives the value. An estimate that ignores the cut uses the center of the whole curve, a score that no skipped token has. (Drawn for $\sigma=3$ and $c=\mu+2.1\,\sigma$, close to the medians of real heads.)}
\label{fig:cut}
\end{figure}

\Cref{fig:cut} shows what follows. The attention weight of a token is $e^{s}$. Multiplying a bell curve by $e^{s}$ gives a bell curve of the same width, moved to the right by $\sigma^2$ and multiplied by the constant $e^{\mu+\sigma^2/2}$. This moved curve tells us where the attention weight lies. Its center is far above the typical score, because a few tokens with high scores carry most of the weight. The skipped tokens lie to the left of the cut. The area of this part gives their weight. Its center gives their mean score, weighted by attention, and at this score we read their average value from the straight line.

\roomfor{12}
\begin{proposition}[Weight and value of the skipped tokens]\label{thm:closed}
Let $\Phi$ and $\phi$ be the distribution function and the density of the standard Gaussian, $h=\phi/\Phi$, and $\alpha=(c-\mu-\sigma^2)/\sigma$, the signed distance from the center of the moved curve to the cut in units of $\sigma$. Under these assumptions, with $n_F$ far tokens and a fixed cut $c$, let $\hat Z$ be the expected total weight of the far tokens below $c$, and $\hat b$ the expected sum of their $e^{s_i}v_i$ divided by $\hat Z$. Then
\begin{align}
\hat Z \;&=\; \underbrace{n_F\,e^{\mu+\sigma^2/2}}_{\text{the whole curve}}\qquad\underbrace{\Phi(\alpha)}_{\mathclap{\text{share below the cut}}}\,,\label{eq:mass}\\
\hat b \;&=\; \vbar+\kappa\,\underbrace{\Big(1-\frac{h(\alpha)}{\sigma}\Big)}_{\text{less than }1}.\label{eq:value}
\end{align}
\end{proposition}

The proof completes a square in the exponent (\Cref{app:proofs}). In \Cref{fig:cut}, the center of the blue part is $\tilde\mu=\mu+\sigma^2-\sigma h(\alpha)$, and at this score the straight line has the value \eqref{eq:value}. The function $h$ is known as the inverse Mills ratio; it also appears in Heckman's correction. The tail token puts $\hat Z$ and $\hat b$ in place of $Z_{\rm skip}$ and $b$ in \Cref{eq:dense}. If nothing is cut off ($c\to\infty$), then $\Phi(\alpha)\to1$ and $h(\alpha)\to0$, and we are back at the formulas for a complete group. So the two extra factors are exactly the correction for the selection. In the head of \Cref{fig:idea}, they are 0.14 for the weight and 0.49 for the covariance term.

\paragraph{What happens without the two factors} An uncut curve goes on above the cut, where no skipped token exists. The weight $e^{s}$ is largest exactly there, so this empty part of the curve dominates the estimate. On Qwen3-1.7B, the uncut weight is typically more than five times the true weight of the skipped tokens. In one case out of ten it is more than 25,000 times the true weight, and the extra token takes almost all the attention (\Cref{tab:heads}). The value has the same problem in a milder form: without its factor, it typically lies about twice as far from the mean value $\vbar$ as it should. Under our assumptions, both errors always have this direction (\Cref{prop:wrong} in \Cref{app:proofs}).

\paragraph{Why such a simple estimate can work} A sum of exponentials is usually hard to predict from a mean and a variance, because a few very large terms make up most of the sum. The cut removes exactly these terms. Even if the bell curve were exactly right, the total weight would vary by chance: by a few percent with the cuts that we see in practice, and by about $\pm$50\% without a cut (for a typical spread of the scores, \Cref{app:proofs}). The bell curve does not even have to fit the highest scores, and often it does not (\Cref{fig:idea}c and \Cref{app:heads}): only its part below the cut is used.

\qparagraph{Why not estimate everything and subtract?} One could estimate the weight of \emph{all} far tokens by $n_F\,e^{\mu+\sigma^2/2}$ and subtract the exact weight of the $K$ tokens that were read. This gains nothing. The softmax adds the exact weight of these $K$ tokens, the estimate subtracts it again, and only the poor estimate for all far tokens is left, as if the index had read nothing. With the cut, the $K$ tokens are never a part of the estimate.

\subsection{What the decoder has to store}\label{sec:sums}

The mean and the variance of the scores depend on the query, but they can be computed from statistics that do not. Let $\bar k$ be the mean key of the far tokens, $C_{kk}$ the covariance matrix of their keys, and $C_{vk}$ the covariance matrix between their values and keys. Then
\begin{equation}\label{eq:exact}
\mu=q^\top\bar k,\qquad \sigma^2=q^\top C_{kk}\,q,\qquad \kappa=C_{vk}\,q .
\end{equation}
The decoder keeps running sums from which these follow: the number of far tokens, the sums of their keys and of their values, and two $d\times d$ matrices of products, where $d$ is the dimension of a head. (All keys are taken after the position encoding, as the softmax sees them.) When a token leaves the recent window, it is added to the sums. For the tail token, nothing has to be trained or tuned.

We take the statistics over \emph{all} far tokens, including the ones that were read. This has two advantages. First, the sums are the same for every query, so all query heads that share the same keys and values (grouped-query attention) can use one copy. Second, the estimate is more accurate than with statistics of the skipped tokens alone (\Cref{app:parent}). The two matrices take less than 2\% of the memory of the keys at 32,000 tokens.

\subsection{One decoding step}\label{sec:step}

\begin{figure}[t]
\centering
\includegraphics[width=\linewidth,alt={Flow chart of one decoding step of one head: the index finds the best K tokens, they are read, running sums give the statistics of the scores, the tail token is computed below the cut, and the softmax combines everything.}]{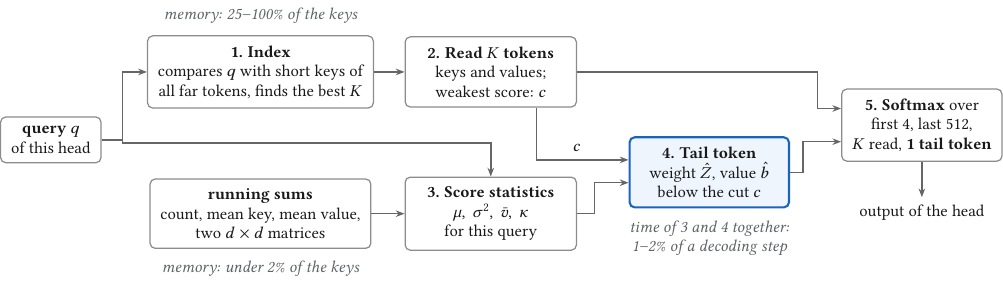}
\caption{\textbf{One decoding step of one head.} The tail token (blue box) needs only two things: running sums that the decoder updates once per token, and the score of the weakest token that was read. The gray notes give its cost and the cost of the index, compared with the memory of the keys and the time of a whole decoding step.}
\label{fig:step}
\end{figure}

\begin{algorithm}[t]
\caption{One decoding step of one attention head with a tail token}
\label{alg:sct}
\begin{algorithmic}[1]
\State add the token that has just left the recent window to the running sums
\State $\cR\gets$ the $K$ far tokens that the index finds for $q$;\quad $c\gets$ the score of the weakest token in $\cR$
\State $\mu,\sigma^2,\vbar,\kappa\gets$ statistics of the scores and values of all $n_F$ far tokens, including $\cR$ \Comment{\Cref{eq:exact}}
\State $\alpha\gets(c-\mu-\sigma^2)/\sigma$
\State $\log\hat Z\gets\log n_F+\mu+\sigma^2/2+\log\Phi(\alpha)$ \Comment{$\Phi$, $\phi$: distribution function and density of $N(0,1)$}
\State $\hat b\gets\vbar+\kappa\,\big(1-h(\alpha)/\sigma\big)$ \Comment{$h=\phi/\Phi$}
\State \Return softmax average over the first tokens, the recent window, $\cR$, and one token with score $\log\hat Z$ and value $\hat b$
\end{algorithmic}
\end{algorithm}

\Cref{fig:step} and \Cref{alg:sct} put the pieces together. Lines 1 and 3 to 6 are what the tail token adds; the rest is ordinary sparse attention.

\paragraph{The index} The method should work with any index that returns individual tokens with (nearly) the highest scores; we tested one. Ours is simple and is not a contribution of this paper; similar ones exist \citep{loki2024,kqsvd2025,jssa2026}. For every query head, each far token stores a \emph{short key}: its key projected onto a few fixed directions (16 numbers in place of 128 for the Qwen3 models). The query is compared with all short keys, the best $4\times K$ candidates are scored with their full keys, and the best $K$ of them are read. Several query heads share the same full keys, but each has its own short keys. Together the short keys therefore take between 25\% and 100\% of the memory of the keys, depending on the model. Like dense attention, the scan of the short keys takes longer when the context grows, but it reads less (\Cref{sec:cost}). The directions are computed once from four calibration documents (\Cref{app:index}). On long books, this index finds about nine out of ten of the strongest far tokens. \Cref{app:recipe} lists the practical details for an implementation.

\subsection{What the tail token cannot repair}\label{sec:split}

An index makes mistakes. Sometimes it misses a token that scores above the cut. Such a token is neither read nor described by the formulas, which speak only about tokens below the cut. The error of a head therefore has two parts: the error of the estimate below the cut, and the loss of the strong tokens that the index missed (\Cref{prop:anyread} in \Cref{app:proofs}). No estimate of what lies below the cut can remove the second part; only a better index can. In our experiments the missed tokens typically hold only 6--7\% of the skipped weight (\Cref{tab:heads}). In a single decoding step this loss is small. But over many steps, it causes most of the error that is left with our index (\Cref{sec:perfect}).

\section{Experiments}\label{sec:exp}

After the setup, each subsection asks one question and begins with the short answer, in bold. The last subsection collects the limits.

\subsection{Setup}\label{sec:protocol}

\paragraph{Models and text} We use open base models: Qwen3 with 1.7B, 4B and 8B parameters \citep{qwen3} and Granite-3.3 with 2B parameters \citep{granite33}, called Granite below. The main tests use long books \citep{pg19} in five settings: the three Qwen3 models with 32,000 tokens of context, Granite with 64,000 tokens, and Qwen3-1.7B with 64,000 tokens. The last one is twice the length that the model was trained for; we use YaRN \citep{yarn2023}, the usual extension of its position encoding. Two further tests use scientific articles \citep{arxivsum} and source code \citep{codeparrot}, joined one after the other until the context is full.

\paragraph{What we measure} Sparse attention tries to give the same output as the dense model with less work. Our main measure is therefore the KL divergence (in nats) from the dense model's distribution of the next token to that of the sparse model. When we say that one method is twice as far from the dense model as another, we mean that this KL divergence is twice as large. Two numbers give a sense of scale. If a text had been written by the dense model itself, a KL divergence of 0.005 would raise its perplexity by 0.5\%. And when dense attention itself is computed with fast 16-bit arithmetic, the divergence from exact 32-bit attention is already 0.0015--0.0017 (\Cref{app:kernels}). We also report the rise in perplexity on real text and the accuracy on tasks. ``Typically'' refers to the median. Intervals in square brackets are 95\% bootstrap intervals over documents or prompts, unless a caption says otherwise. With only eight documents they are somewhat too narrow (\Cref{app:protocol}).

The sparse method replaces attention in all layers and heads. On books, articles and code it is used at every position after the first few thousand tokens (\Cref{app:protocol}), so its errors can build up. The usual protocol, which processes the prompt with dense attention, gives the same picture (\Cref{app:resa}).

\paragraph{Comparing at the same speed} A method that reads more tokens comes closer to the dense model, but is slower. We therefore compare methods at the same measured time. All methods, dense attention included, are written as optimized GPU programs (kernels) in the same framework, and we measure the time of one attention layer on one GPU (RTX~3090), with one sequence at a time unless we say otherwise. Every competitor was run with several budgets, that is, numbers of tokens that it may read. From the budgets just below and just above our time we interpolate the KL divergence that it would reach in exactly our time (linearly in its logarithm). We measured the times on random keys and values and fixed them before the tests, so that they could not depend on the results. (With real keys and values Quest gains a little; \Cref{sec:long} gives both.) The KL divergences and the task results come from a reference implementation in PyTorch, which agrees closely with the kernels on real text (\Cref{app:kernels}).

\paragraph{Compared methods} \emph{Plain top-$K$} is our own index without the tail token. \emph{Quest} \citep{quest2024} divides the context into pages of 16 tokens, computes an upper bound on the scores in each page, and reads the most promising pages. We use our own implementation, written after its paper, not the code of its authors. The \emph{published formulas} are those of \Cref{tab:formulas}. We test them with our index, not the complete systems that they come from, and give them the exact statistics of the skipped tokens, which is more than these methods have in practice. TailM fits its numbers to one fixed context, so we compare with it where the context is fixed (\Cref{sec:ablation}). \Cref{app:knobs} lists the constants of every method and how we set them.

\paragraph{Predictions first} We wrote down the expected result of every test, and the rule for its success, before we ran it. Of 86 such statements about the method, 84 held. \Cref{app:protocol} explains the procedure and names what failed.

\subsection{Is the estimate accurate on real heads?}\label{sec:fit}

\answer{Yes. The tail token makes the error of a typical head about four times smaller.} For every layer and head of two models, we compare the estimates with the exact weight and the exact average value of the skipped tokens, on four books that we used only during development.

The weight of the tail token is typically about 13\% too small. Most of this is the weight of the strong tokens that the index missed, which the formula cannot include: against the tokens below the cut alone, it is only about 4\% too small. For the output of a head, plain top-$K$ has a median error of about 6\%, relative to the norm of the exact output. The tail token reduces it to 1.5\%, and it lowers the error in every layer (\Cref{fig:fit}). It makes the output worse in fewer than 1\% of all cases. \Cref{tab:heads} in the appendix shows how much these numbers vary.

\begin{figure}[t]
\centering
\includegraphics[scale=1,alt={Two plots of the median error of the output of a head in each layer, for Qwen3-1.7B and Qwen3-4B. In every layer the tail token has the lowest error and plain top-K the highest.}]{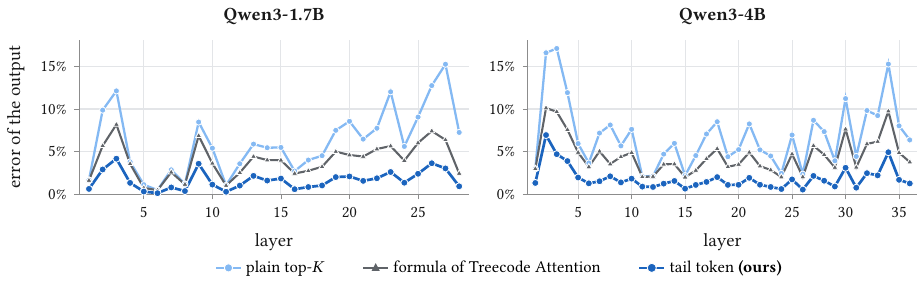}
\caption{\textbf{The tail token lowers the error in every layer.} Median error of the output of a head in each layer, relative to the norm of the exact output (four books of 32,000 tokens, $K=256$). We show Treecode Attention \citep{treecode2026}, the best published formula here that needs no fitted constant; \Cref{fig:ablation} shows the others.}
\label{fig:fit}
\end{figure}

\subsection{Does each correction matter?}\label{sec:ablation}

\begin{figure}[t]
\centering
\includegraphics[scale=1,alt={Dot plot of the KL divergence relative to our tail token for three combinations of model and budget. Every version with a part removed, every published formula and plain top-K lies above 1.}]{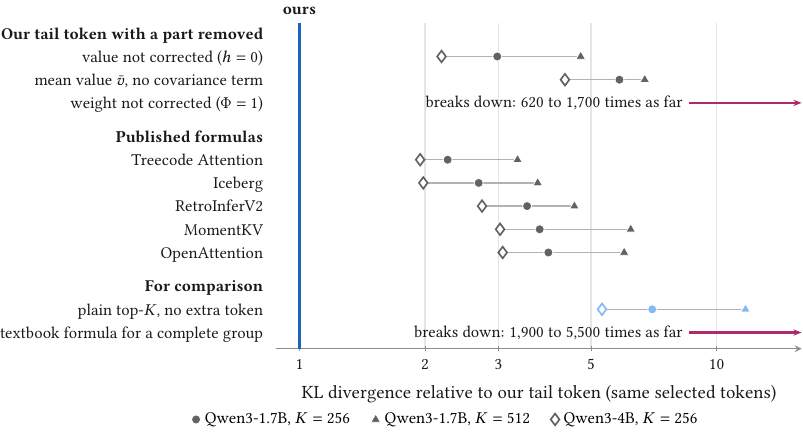}
\caption{\textbf{The cut matters twice.} Without the cut in the weight, the model breaks down. With the weight corrected but not the value, the model is still two to five times as far from the dense one. The axis shows the KL divergence from the dense model, relative to our tail token (1, blue line), on the same selected tokens (eight books, not those of \Cref{fig:perfect,fig:frontier}). Three marks per row: three combinations of model and budget. The published formulas are those of \Cref{tab:formulas} and get the exact statistics of the skipped tokens, which favors them; SparQ (\Cref{app:perfect}) and TailM (below) are discussed separately. \Cref{tab:ablation} gives the numbers.}
\label{fig:ablation}
\end{figure}

\answer{Yes. Without the cut, the weight breaks the model. Once the weight is right, the correction of the value is the largest single step.} We remove one part of the tail token at a time. The index and the selected tokens stay the same. \Cref{fig:ablation} shows the results for three combinations of model and budget on eight test books.

\paragraph{The weight} Without the factor $\Phi(\alpha)$, the empty part of the curve above the cut dominates the estimate (\Cref{sec:closed}), and the model breaks down. It is then about a hundred times as far from the dense model as plain top-$K$, which has no extra token at all. The textbook formula for a complete group fails in the same way, even when it is applied to the skipped tokens alone. So an extra token with a wrong weight can be much worse than none. The weight $n'e^{\mu'}$, which leaves the variance out, is safe but errs in the other direction: on real heads it is typically only 4\% of the true weight. (It is less wrong in the heads that skip the most weight, and so it still helps.)

\paragraph{The value} From plain top-$K$ to the full tail token, the KL divergence falls in three steps. The first step is the right weight, together with the plain mean value. The second is the covariance term, which earlier methods also use. The third is the correction of this term for the cut, which is new. In all three combinations this last step is the largest one: it divides the KL divergence by 2.2--4.7.

\paragraph{Published formulas} We then replaced both of our formulas by those of \Cref{tab:formulas}. They avoid the breakdown, because they limit the weight. But on the same selected tokens even the best of them is 1.9--3.3 times as far from the dense model as our tail token.

\paragraph{A formula against a fit} TailM uses the same cut for the weight, but fits a factor for the weight and a map for the value to each context. This works only when the context is known in advance, for example when many questions are asked about one document. We therefore compare the two methods on the 256 tokens that follow a fixed context of 32,500 tokens, on 16 more books. TailM is a little closer to the dense model than our tail token on Qwen3-1.7B, and level with it on Qwen3-4B (0.86 and 1.01 times as far; \Cref{app:fixed}). On many-shot classification, its accuracy is up to 1.3 points higher (\Cref{app:icl}). So our two formulas nearly match a fit that takes about half a minute for each context.

\subsection{How much better could it get?}\label{sec:perfect}

\begin{figure}[t]
\begin{minipage}[c]{0.565\linewidth}
\includegraphics[scale=1,alt={Bar chart of the distance from dense attention, relative to our method: our index without a tail token 5.9 times, a perfect index without a tail token 7.3 times, our index with exact numbers 0.86 times, a perfect index with our tail token 0.63 times.}]{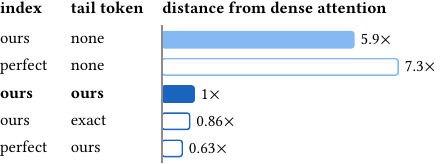}
\end{minipage}\hfill
\begin{minipage}[c]{0.415\linewidth}
\caption{\textbf{A better index pays off only together with the tail token.} KL divergence from dense attention, relative to our method, on long books with $K=256$ (geometric mean over Qwen3-1.7B and 4B). Outlined bars are possible only in an experiment: a perfect index reads exactly the 256 strongest tokens, and ``exact'' means the exact weight and value of the skipped tokens below the cut. \Cref{tab:perfect} gives the numbers.}
\label{fig:perfect}
\end{minipage}
\end{figure}

\answer{Better formulas alone would bring little, a better index more. But a better index pays off only together with the tail token.} Two parts of our method are not perfect. The tail token is only an estimate, and the index misses some of the strong tokens. In an experiment we can repair each part while the other one stays as it is (\Cref{fig:perfect}).

\paragraph{Exact numbers for the tail token} First we gave the tail token the \emph{exact} weight and the \emph{exact} average value of all skipped tokens below the cut, the two numbers that our formulas estimate. (The strong tokens that the index missed are still left out, so this is not yet the exact token of \Cref{eq:dense}.) The KL divergence fell by only 14\%. So with our index, most of the remaining error comes from the missed tokens, and better formulas would gain little.

\paragraph{A perfect index} Then we went back to our formulas and gave them an index that reads exactly the 256 strongest tokens. Now the KL divergence fell by 37--38\%. What is left is the error of our formulas alone. The two gains do not add up to 100\%: together, the two errors do less harm than the sum of both (\Cref{app:perfect}).

\paragraph{An index without a tail token} The clearest result comes from the perfect index \emph{without} a tail token. It is 6.4--8.3 times as far from the dense model as our method, and even farther away than plain top-$K$ with our own, imperfect index. With 1,024 tokens the order is the same (\Cref{app:perfect}). A perfect index has little to gain: the strong tokens that our index misses typically hold only 6--7\% of the skipped weight. The rest lies on the many tokens below the cut, and no index would read those. Earlier work has also found that even a perfect choice of tokens is not enough \citep{vattention2025,certified2026}.

\paragraph{One step is not like many steps} In all these runs the recent tokens, too, were computed by the sparse model, as in real decoding. On two development books we also ran every decoding step on its own, so that all earlier tokens had the exact keys and values of the dense model. Then the order was reversed (\Cref{app:perfect}). In a single step, the exact numbers for the tail token remove 77\% of the KL divergence, and a perfect index only 16\%. The outputs of the individual heads show the same (\Cref{tab:heads}). So over many steps errors feed back through the recent tokens, and the loss of strong tokens is what grows most. A test on single heads or single steps can therefore point to the wrong part of a method.

\subsection{Is it closer to dense attention at the same speed?}\label{sec:long}

\begin{figure}[t]
\centering
\includegraphics[scale=1,alt={Five plots of the KL divergence against the time of an attention layer, one for each setting on long books. At equal time, top-K with the tail token is closest to dense attention.}]{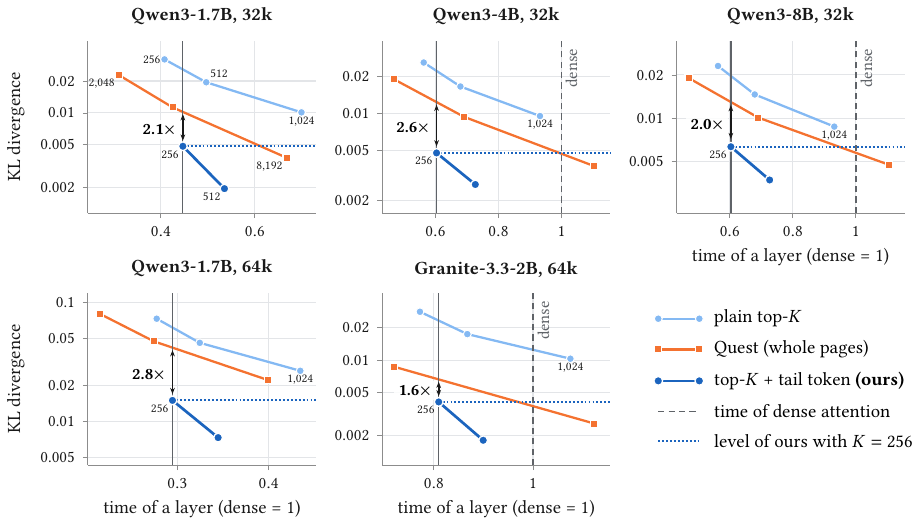}\plotskip
\caption{\textbf{One tail token is worth more than reading 768 more tokens.} Distance from the dense model against the time of an attention layer; lower and further left is better. Each point is one budget (small numbers: tokens read), and shows the average over eight test books. Dotted line: our level with $K=256$; plain top-$K$ stays above it even with 1,024 tokens. Solid vertical line: our time with $K=256$; the arrow on it shows how many times as far Quest is at exactly this time. In the two Qwen3-1.7B panels, dense attention lies to the right of the plot. The scales differ between the panels.}
\label{fig:frontier}
\end{figure}

\answer{Yes on books, by a clear margin. On articles and source code, neither Quest nor our method is clearly better.} \Cref{fig:frontier} plots the KL divergence against the measured time for the five settings on books. \Cref{tab:main} gives the numbers for $K=256$, together with the two other kinds of text.

\begin{table}[t]
\centering
\small\setlength{\tabcolsep}{6pt}
\begin{tabular}{@{}lclrrrrr@{}}
\toprule
 & & KL of & \multicolumn{3}{c}{rise in perplexity} & \multicolumn{2}{c}{speed vs dense} \\
\cmidrule(lr){4-6}\cmidrule(l){7-8}
model, context & our KL & Quest / ours & plain top-$K$ & Quest & ours & layer & step \\
\midrule
\multicolumn{8}{@{}l}{\emph{books}} \\
Qwen3-1.7B, 32k & 0.0048 & 2.1 {\scriptsize[1.9, 2.3]} & 2.8\% & 0.9\% & \textbf{0.4\%} & 2.2$\times$ & 1.29$\times$ \\
Qwen3-4B, 32k & 0.0048 & 2.6 {\scriptsize[2.4, 2.7]} & 1.9\% & 0.8\% & \textbf{0.2\%} & 1.7$\times$ & 1.13$\times$ \\
Qwen3-8B, 32k & 0.0063 & 2.0 {\scriptsize[1.8, 2.2]} & 1.8\% & 0.9\% & \textbf{0.4\%} & 1.7$\times$ & 1.09$\times$ \\
Qwen3-1.7B, 64k & 0.0150 & 2.8 {\scriptsize[2.4, 3.1]} & 9.4\% & 5.2\% & \textbf{0.4\%} & 3.4$\times$ & 1.66$\times$ \\
Granite-3.3-2B, 64k & 0.0041 & 1.6 {\scriptsize[1.3, 2.0]} & 2.5\% & 0.7\% & \textbf{0.4\%} & 1.2$\times$ & 1.09$\times$ \\
\addlinespace[3pt]
\multicolumn{8}{@{}l}{\emph{other text (Qwen3-1.7B, 32k)}} \\
scientific articles & 0.0044 & 1.4 {\scriptsize[1.2, 1.5]} & 1.4\% & \textbf{0.2\%} & 0.4\% & 2.2$\times$ & 1.29$\times$ \\
source code & 0.0023 & 1.2 {\scriptsize[1.0, 1.3]} & 0.4\% & \textbf{0.1\%} & 0.2\% & 2.2$\times$ & 1.29$\times$ \\
\bottomrule
\end{tabular}
\caption{\textbf{Main results} with $K=256$; eight test documents per row. \emph{Our KL}: KL divergence of our method from the dense model. \emph{KL of Quest / ours}: Quest is interpolated at exactly our time. \emph{Rise in perplexity} over the dense model: for plain top-$K$ on the same selected tokens, for Quest at our time (interpolated linearly), and for ours; the best value is bold. \emph{Speed vs dense}: of our attention layer, and of a whole decoding step.}
\label{tab:main}
\end{table}

\paragraph{One token against 768} With 256 tokens and the tail token, the model is closer to dense attention than with 1,024 tokens and no tail token. This holds in all five settings, and on every single book (\Cref{tab:headline}). Plain top-$K$ with 1,024 tokens is still 1.4--2.5 times as far from the dense model, and its attention layer takes 33--56\% more time.

\paragraph{Against Quest} In the time that our method needs with $K=256$, Quest is 1.6--2.8 times as far from the dense model. (If the times are measured on real keys and values, it is 1.4--2.6 times as far, \Cref{app:robust}.) Our output is closer in 39 of the 40 combinations of setting and book. \Cref{fig:frontier} shows the same along the time axis: to come as close to the dense model as our method, Quest needs nearly as much time as dense attention on three of the four models. With $K=512$ the lead grows (\Cref{app:books}).

\paragraph{Why Quest reads more tokens and is still farther from the dense model} Our index looks at one short key of every far token; Quest looks only at one summary of every page. In the time that we need to find and read 256 tokens on Qwen3-1.7B, Quest can therefore read about 4,500 tokens. But most tokens on a good page are weak, and Quest still finds fewer of the strongest tokens than our index. Even so, without the tail token our index is farther from the dense model than Quest in the same time. The tail token turns the weaker method into the stronger one.

\paragraph{What it means for text prediction} Reading only the 256 selected tokens raises the perplexity on books by 1.8--2.8\%, and by 9.4\% for Qwen3-1.7B at twice its training length. With the tail token the rise is 0.2--0.4\% in all five settings. Quest in the same time lies in between (\Cref{tab:main}).

\paragraph{Other kinds of text} On scientific articles and source code, Quest is only a little farther from the dense model than our method, and the perplexity rises only about half as much with Quest as with our method (\Cref{tab:main}). (The KL divergence counts every change of the prediction; the perplexity counts only the probability of the word that really follows.) The comparison with 1,024 selected tokens does not carry over (\Cref{tab:headline}): on articles, 256 tokens and the tail token are about level with them, and on source code 1,024 tokens are closer. Source code is our weakest case. With times measured on real keys, our lead there is gone (\Cref{app:robust}). A likely reason is that tokens that matter often stand next to each other in code, which suits a method that reads whole pages.

\qparagraph{How robust is the lead on books?} It is larger with four sequences at a time, where reading takes a larger part of the time (\Cref{app:batch}). It also holds when the prompt is processed with dense attention and only the continuation is sparse, even if Quest is combined with RESA \citep{resa2026}, a published correction for the skipped part (\Cref{app:resa}). Smaller pages, or a summary token for every skipped page, double the memory of Quest and do not let it catch up (\Cref{app:quest2}).

\subsection{Do the answers change?}\label{sec:tasks}

\answer{Yes, when many examples in the context each contribute a little. Where an answer depends on a few tokens, the answers come closer to those of the dense model, but the accuracy depends on the index.} In all task tests the prompt is processed with dense attention, like a document that was loaded in advance; the question and the answer are then decoded with the sparse method.

\begin{figure}[t]
\centering
\includegraphics[scale=1,alt={Three arrow plots from plain top-K to the same tokens with the tail token: accuracy in many-shot classification, share of RULER answers that equal those of the dense model, and accuracy on RULER.}]{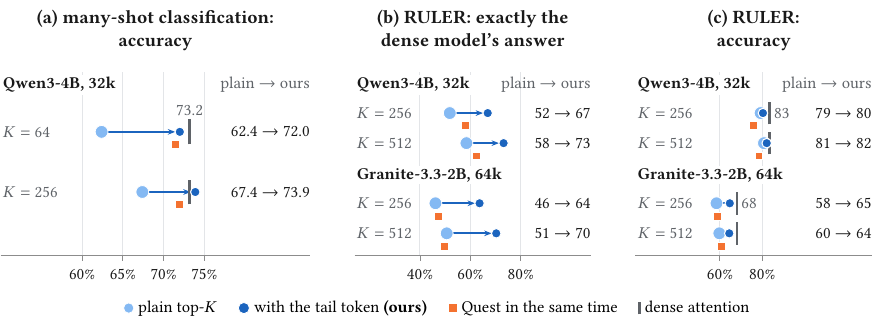}
\caption{\textbf{With the tail token, the answers move toward those of dense attention.} The arrows go from plain top-$K$ to the same selected tokens with the tail token added; the numbers at the right give both. (a)~Many-shot classification with about 2,000 examples in the context (Qwen3-4B, 2,000 questions). (b)~RULER, 13 tasks with 50 prompts each: share of prompts on which the sparse model writes exactly the answer of the dense model (decoding stops when the answer is complete). (c)~RULER: accuracy.}
\label{fig:tasks}
\end{figure}

\paragraph{Many examples, each with a little evidence} In many-shot classification, a model sees a long list of labeled examples and then has to label a new question. This is the task from the introduction. Every example helps a little. Much of the evidence therefore sits in tokens that no index selects. We use the five classification data sets of the HELMET benchmark \citep{helmet2024}, with about 2,000 examples per context, on one model, Qwen3-4B. \answer{Here the tail token clearly helps} (\Cref{fig:tasks}a). With $K=256$, the accuracy rises from 67.4\% with plain top-$K$ to 73.9\%, a gain of 6.5 points [4.6, 8.5]. Dense attention reaches 73.2\%. Quest in the same time is 2.0 points lower [0.3, 3.7]. With only 64 tokens, plain top-$K$ loses much more. The tail token brings back most of the loss, but at this budget Quest is about as good.

\paragraph{Evidence in a few places} RULER \citep{ruler2024} is a collection of 13 synthetic tasks: finding one or several facts hidden in a long text, following chains of variables, counting words, and answering questions. Its measure is the share of the requested items that the answer contains; we call it accuracy. We run it on Qwen3-4B with 32,000 tokens and on Granite with 64,000 tokens. Most answers depend on a few tokens, and the index either finds them or does not. The two counting tasks are an exception: their evidence is spread over the whole text. There the tail token brings back only a small part of the loss (\Cref{app:ruler}), so evidence that is spread out does not guarantee a gain.

On both models, the answers become more similar to those of dense attention (\Cref{fig:tasks}b). With $K=256$, the share of prompts on which the sparse model writes \emph{exactly} the answer of the dense model rises by 15 points on Qwen3-4B and by 18 points on Granite. (A share of 100\% is not a realistic goal: two implementations of the dense model that differ only in rounding agree on 83\% of such prompts.) In the same time, Quest gives the dense model's answer less often than our method on both models, and it is less accurate.

A more faithful answer is not always a better one (\Cref{fig:tasks}c). On Qwen3-4B, plain top-$K$ loses 4.2 points of accuracy against dense attention. The tail token brings back only 1.1 of them, and this may be chance (interval [$-$0.7, 3.0]). On Granite, plain top-$K$ loses 9.7 points, and the tail token brings back 6.3 of them [3.8, 9.0].

\begin{figure}[t]
\centering
\includegraphics[scale=1,alt={One question and three answers. Dense attention gives all four numbers. Plain top-K repeats the first sentence of Pride and Prejudice and gives none. With the tail token, all four numbers are right.}]{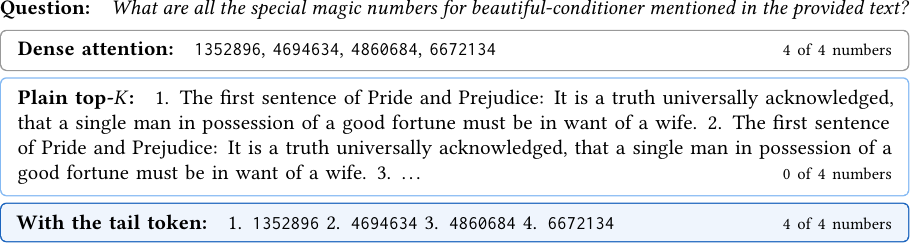}
\caption{\textbf{One prompt, three answers} (Granite-3.3-2B, 64,000 tokens, $K=256$). Four numbers are hidden in a long collection of essays. This is the first prompt of the test set on which dense attention finds all four and plain top-$K$ finds none. The answers are shortened, not edited.}
\label{fig:example}
\end{figure}

The gain on Granite has a visible cause: without the tail token, the model sometimes does not do the task at all. In one of the tasks it has to list four seven-digit numbers that are hidden in the text (\Cref{fig:example}). With plain top-$K$, the answer contains no such number at all on 39 of 50 prompts, with the tail token on 24, and with dense attention on 11. \Cref{app:ruler} lists all thirteen tasks.

\subsection{What does it cost?}\label{sec:cost}

\begin{figure}[t]
\begin{minipage}[c]{0.56\linewidth}
\includegraphics[scale=1,alt={Plot of the speed of a whole decoding step relative to dense attention against the length of the context, for four models. The gain grows with the length, up to 2.3 times at 128,000 tokens for Qwen3-1.7B.}]{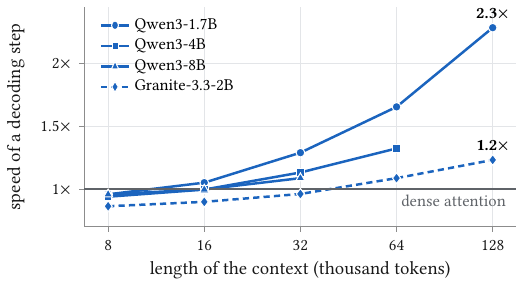}
\end{minipage}\hfill
\begin{minipage}[c]{0.42\linewidth}
\caption{\textbf{The longer the context, the larger the gain.} Speed of a whole decoding step with our method ($K=256$), relative to dense attention, with one sequence at a time. Below the line, dense attention is faster. Granite breaks even later, because its index is as large as its keys. At longer contexts, Qwen3-4B and 8B do not fit into the GPU memory.}
\label{fig:speed}
\end{minipage}
\end{figure}

\answer{The tail token costs very little time, but the index takes memory.} The tail token takes 1--2\% of a whole decoding step, as much time as reading about 100 more tokens. Its two matrices take less than 2\% of the memory of the keys.

The short keys of the index are the larger cost. They take 25--100\% of the memory of the keys, because every query head has its own short keys, although several query heads share the same keys. Quest needs only 12.5\%, two vectors for each page of 16 tokens. So our comparisons are at equal time, not at equal memory. An index with one short key per shared key would need much less \citep{jssa2026}; we have not tested the tail token with one. When a new prompt arrives, the short keys and the sums have to be built once. This takes less than 2\% of the time that the dense model needs to process the prompt.

In the five settings on books, a whole decoding step is 1.1--1.7 times as fast as with dense attention, and the gain grows with the length of the context (\Cref{fig:speed}). Two things limit it. One is the part of the step that is not attention; it is smallest for Qwen3-1.7B, which therefore gains most. The other is the scan of the index. On Granite, whose short keys are as large as its keys, our layer still takes 81\% of the time of dense attention at 64,000 tokens. The scan also sets a ceiling: at any length, the layer can be at most 8 times as fast on Qwen3-1.7B, 4 times on Qwen3-4B and 8B, and 2 times on Granite. The tail token itself adds no speed. It brings the output closer to that of dense attention, at almost no cost.

\subsection{Limits: where does it not help?}\label{sec:fails}\label{sec:limits}

\begin{itemize}
\item \textbf{Short contexts.} At 8,000 tokens, with one sequence at a time, our decoding step is slower than the dense one on every model that we timed (\Cref{fig:speed}).
\item \textbf{Text other than books.} The clear results hold for long books. On scientific articles and source code, our method is about level with Quest. And 1,024 selected tokens without a tail token are about as good as our 256 on articles, and better on source code (\Cref{sec:long}).
\item \textbf{Models whose query heads do not share keys.} On SmolLM2-1.7B \citep{smollm2} at 8,000 tokens, our method was 3 to 10 times as far from the dense model as Quest. In this model every query head has its own keys, and in the time that our index needs, Quest can read a large part of the whole context (\Cref{app:short}, with a cheaper form of the tail token).
\item \textbf{Answers that depend on a few tokens.} On RULER with Qwen3-4B, reading more tokens works about as well: plain top-$K$ with $K=512$ takes a little more time than the tail token with $K=256$, and is about as accurate. The tail token cannot find a fact that the index has missed (\Cref{sec:split}). On Granite, the formula of Treecode Attention raises the accuracy almost as much as our tail token (by 5.8 and 6.3 points), but its answers agree with the dense model less often.
\item \textbf{Whole pages.} The tail token needs an index that selects individual tokens. Added to Quest, which reads whole pages, it helped on one model and not on another (\Cref{app:anyread}).
\item \textbf{No guarantee.} Real scores are not exactly a bell curve, and values are not exactly linear in the score. Some methods come with a proven bound on the weight that they leave out \citep{prhs2026,ssa2026}; ours does not.
\item \textbf{Calibration of the index.} The tail token needs no calibration, but the directions of our index come from four documents of the same kind of text. On a different kind of text the index is less accurate; directions that also use the prompt itself reduce this loss (\Cref{app:icl}).
\item \textbf{Not tested.} Models with more than 8B parameters, the quality of the output beyond 64,000 tokens, instruction-tuned models, reasoning, long free-form answers, and other types of GPUs.
\end{itemize}

\paragraph{When to use it} The tail token is worth adding when the decoder already selects individual tokens. It helped most when many examples in the context each contribute a little, or when the output should stay close to that of the dense model. It adds little when an answer depends on one fact that the index finds anyway. The whole pipeline is worth using when the context is long and the query heads share keys. In our only test without shared keys, at 8,000 tokens, Quest was the better choice.

\section{Related work}\label{sec:related}

\paragraph{Which tokens to read} Sparse decoders keep the first tokens and a recent window \citep{streamingllm2023} and add tokens that fit the query. Loki \citep{loki2024} and many later methods select individual tokens by approximate scores \citep{infinigen2024,shadowkv2025,synk2025,kqsvd2025,lrqk2025,saki2026,jssa2026,nearfar2026}. Quest \citep{quest2024} and UNIQUE \citep{unique2026} read whole pages, RetroInfer \citep{retroinfer2025} searches clusters, and MagicPIG \citep{magicpig2024}, vAttention \citep{vattention2025} and stratified sparse attention \citep{strat2026} read a random sample and reweight it. In principle, the tail token can be added to any method that selects individual tokens; we tested it with one index.

\paragraph{Formulas for a complete group of tokens} Many methods summarize tokens by a mean, or by a mean and a covariance. Such summaries stand for pages, clusters or merged tokens \citep{muse2025,cobs2026,tilt2026,compkv2026,surrogate2026,facet2026}, and also for everything that a sparse decoder does not read (\Cref{tab:formulas}), in video generation as well \citep{uta2026,spade2026}. An early example is SparQ \citep{sparq2024}, which adds the mean value of the context, weighted by the share that rough scores give to the skipped tokens. (With our index, even the exact weight would not help without a better value, \Cref{app:perfect}.) The formulas describe a group from which nothing was taken away. This is right for a page or a cluster, but not for what remains after individual tokens were selected by their score. Iceberg \citep{iceberg2026} observed that the textbook weight $n'e^{\mu'+\sigma'^2/2}$ comes out far too large, and fits a constant per head against it. Our analysis explains this observation and replaces the constant by a formula.

\paragraph{Subtracting what was read} Other methods start from an estimate for all tokens and subtract the part of the tokens that were read \citep{scatterbrain2021,rma2026,spla2026,lod2026,resa2026}. This works when the estimate gives every token a number of its own, for example a product of features: then the estimate for the tokens that were read can be taken out. A mean and a covariance give no such numbers (\Cref{sec:closed}). A related study used the simplest summary, with the weight $n'e^{\mu'}$, after a selection by an index \citep{meverseen2026}. Its author also put the exact weight or the exact value in place of the estimate. The exact value roughly doubled the benefit; the exact weight alone did not help, as in our tests.

\paragraph{The cut in earlier work} The mean of a truncated log-normal variable is classical, and so is the inverse Mills ratio, on which Heckman's correction rests \citep{heckman1979}. In attention, truncated moments have been used to choose $K$ \citep{tzachristas2025} and to select pages \citep{entmaxkv2026}. Closest to us, the public code of TailM \citep{tailm2026} contains the weight of \Cref{eq:mass}, combined with a fitted factor, and corrects the value by a map that is fitted to each context. \citet{salishev2026} show that the best estimate of the skipped weight is its expectation given the scores that were read, and leave its computation to future work. We searched papers and public code up to 22 December 2026 and found no formula that corrects the \emph{value} of the skipped tokens for the selection.

\section{Conclusion}

Sparse attention selects some tokens by their score. What it leaves behind is not a random sample of the context. It is a sample with its top cut off, and the decoder knows the height of the cut. If we take the cut into account, the well-known formulas with a mean and a covariance get two additional factors. The result is one extra token per head. It needs no training, costs almost no time, and removes most of the loss in perplexity that plain top-$K$ causes on long books. For a decoder that already selects individual tokens, it takes five lines of pseudocode (\Cref{alg:sct}) and two small matrices per key--value head.

The next step is a better index. The strong tokens that ours misses cause most of the error that is left in the prediction, and its short keys are the largest cost. With a perfect index, the error of the two formulas would be what remains (\Cref{sec:perfect}). The argument itself is more general than our pipeline. Whenever individual items are selected by a score and the rest is summarized, the summary should know where the selection stopped.

\clearpage
\appendix
\crefalias{section}{appendix}\crefalias{subsection}{appendix}
\section{Proofs}\label{app:proofs}

This appendix proves the statements of \Cref{sec:method} and adds two that the main text only mentions: how wrong the estimates are without the cut (\Cref{prop:wrong}), and the two sources of the error of a head (\Cref{prop:anyread}). Every lemma and every proposition also has a numerical check in the released code.

Throughout, $\phi$ and $\Phi$ are the density and the distribution function of the standard Gaussian, and $h=\phi/\Phi$. For a Gaussian $N(\mu,\sigma^2)$ and a cut $c$ we write $\beta=(c-\mu)/\sigma$ and $\alpha=\beta-\sigma$; this is the $\alpha$ of \Cref{thm:closed}.

\paragraph{Proof of \Cref{lem:selection}} Fix a set $r$ of $K$ indices. The event that $r$ is the set of tokens that were read is $\{\min_{i\in r}s_i>\max_{j\notin r}s_j\}$, and $c=\min_{i\in r}s_i$ is a function of the read pairs. Given the read pairs, the event is $\bigcap_{j\notin r}\{s_j<c\}$, a product event for the independent skipped pairs. Conditioning independent random elements on a product event keeps them independent and conditions each of them on its own factor. (Only independence and continuous scores are used; without identical distributions, pair $j$ has its own law given $s_j<c$.) \qed

\begin{lemma}[Cut and tilted Gaussians]\label{lem:tn}
Let $X\sim N(\mu,\sigma^2)$. Then
\begin{enumerate}
\item[(i)] $\E[X\mid X\le c]=\mu-\sigma h(\beta)$ and $\Var[X\mid X\le c]=\sigma^2\big(1-\beta h(\beta)-h(\beta)^2\big)$;
\item[(ii)] $\E[e^X\mathbf 1\{X\le c\}]=e^{\mu+\sigma^2/2}\,\Phi(\alpha)$;
\item[(iii)] for every real $t$, the law with density proportional to $e^{tx}$ times the density of $X$ on $(-\infty,c]$ is $N(\mu+t\sigma^2,\sigma^2)$ cut at $c$; for $t=1$ its mean is $\tilde\mu=\mu+\sigma^2-\sigma h(\alpha)$;
\item[(iv)] $\E[e^{2X}\mathbf 1\{X\le c\}]=e^{2\mu+2\sigma^2}\,\Phi(\beta-2\sigma)$.
\end{enumerate}
\end{lemma}
\begin{proof}
Complete the square: $e^{tx}\phi\big(\tfrac{x-\mu}{\sigma}\big)=e^{t\mu+t^2\sigma^2/2}\,\phi\big(\tfrac{x-\mu-t\sigma^2}{\sigma}\big)$, and integrate over $(-\infty,c]$ for $t=1$ and $t=2$. Part (i) is the standard result for a Gaussian that is cut from above; it follows by integrating $x\,\phi(x)$ and $x^2\phi(x)$ by parts. The mean in (iii) is (i) applied to $N(\mu+\sigma^2,\sigma^2)$.
\end{proof}

\begin{lemma}[Selection by score leaves the straight line unchanged]\label{lem:reg}
If $\E[V\mid X]=v_0+BX$, then for every set $A$ of scores with positive probability, $\E[V\mid X\in A]=v_0+B\,\E[X\mid X\in A]$ and $\Cov(V,X\mid X\in A)=B\Var(X\mid X\in A)$.
\end{lemma}
\begin{proof}
Condition on $X$ first; the event $\{X\in A\}$ depends on $X$ only.
\end{proof}

\paragraph{Proof of \Cref{thm:closed}} Under the model, $\E[\sum_{i}e^{s_i}\mathbf 1\{s_i<c\}]=n_F\,\E[e^X\mathbf 1\{X\le c\}]$, which is \eqref{eq:mass} by \Cref{lem:tn}(ii). For the value, condition on the scores first: $\E[\sum_i e^{s_i}v_i\mathbf 1\{s_i<c\}]=n_F\,\E\big[e^X\mathbf 1\{X\le c\}\,(\vbar+\tfrac{\kappa}{\sigma^2}(X-\mu))\big]$. Dividing by the first expectation leaves the straight line, evaluated at the mean of the tilted cut law, which is $\tilde\mu$ by \Cref{lem:tn}(iii). So the value is $\vbar+\tfrac{\kappa}{\sigma^2}(\tilde\mu-\mu)=\vbar+\kappa\,(1-h(\alpha)/\sigma)$. \qed

\paragraph{A random cut} In practice $c$ is itself the $K$-th highest score. By \Cref{lem:selection}, given the read pairs, the $n'$ skipped scores are independent draws from $N(\mu,\sigma^2)$ cut at $c$. So the expectation of $Z_{\rm skip}$, still given the read pairs, is $n'\,e^{\mu+\sigma^2/2}\,\Phi(\alpha)/\Phi(\beta)$, with the same average value \eqref{eq:value}. The two versions of the weight differ by the factor $n'/(n_F\Phi(\beta))$, the number of skipped tokens divided by the number that the bell curve predicts below the cut. For a typical head this factor is 1.01. We use \eqref{eq:mass}, which needs no extra step.

\paragraph{Why chance errors are small below the cut} Suppose that the bell curve is exactly right. Given the read pairs, the squared relative error of a sum of $n'$ skipped terms has expectation $\mathrm{CV}^2/n'$, where $\mathrm{CV}$ is the coefficient of variation of one term:
\[
\mathrm{CV}^2=\frac{e^{\sigma^2}\,\Phi(\beta-2\sigma)\,\Phi(\beta)}{\Phi(\alpha)^2}-1\;\le\;e^{\sigma^2}-1 ,
\]
by \Cref{lem:tn}(ii) and (iv) and the log-concavity of $\Phi$. Without a cut, $\mathrm{CV}^2=e^{\sigma^2}-1$, which is 8,102 at $\sigma=3$. With a cut at $\beta\in[1.5,3.5]$ and $\sigma=3$ it lies between 4.8 and 104. For $n'=31{,}000$ skipped tokens this is a relative error of 51\% without a cut, and of 1.2\% to 5.8\% with it. The errors that we measure on real heads are larger (\Cref{sec:fit}), so they come mostly from the misfit of the curve and from missed tokens.

\begin{proposition}[How wrong the estimates are without the cut]\label{prop:wrong}
In the model of \Cref{thm:closed}:
\begin{enumerate}
\item[(i)] With the statistics of all far tokens, the uncut weight $n_F\,e^{\mu+\sigma^2/2}$ is $1/\Phi(\alpha)>1$ times the weight \eqref{eq:mass}. The uncut value moves from $\vbar$ by $\kappa$, while the true move is $\kappa\,(1-h(\alpha)/\sigma)$. The factor is always below 1. (It becomes negative only when $h(\alpha)>\sigma$, that is, when the center $\tilde\mu$ lies below the mean $\mu$. With a cut at $\beta\ge1.5$ this needs $\sigma<0.19$.)
\item[(ii)] With the statistics of the skipped tokens themselves (mean score $\mu'$, variance $\sigma'^2$, covariance $\kappa'$ between value and score), the first-order weight $n'e^{\mu'}$ is always too small, the second-order weight $n'e^{\mu'+\sigma'^2/2}$ is always too large (in expectation under the model), and the true move of the value is $\theta\kappa'$ with $0<\theta<1$.
\end{enumerate}
\end{proposition}
\begin{proof}
(i) follows from \eqref{eq:mass} and \eqref{eq:value}, since $h>0$. (ii) In words: a bell curve that is cut at the top is skewed to the left, so its mean and variance promise more high scores than there are. In formulas, let $m=\mu'$ and $w=\sigma'^2$ be the mean and the variance of the cut law (written without a prime, because primes now mean derivatives), and $\Lambda(t)=\ln\E[e^{tX}\mid X\le c]$ for the law of the skipped scores. Then $\Lambda(0)=0$, $\Lambda'(0)=m$, $\Lambda''(0)=w$, and by \Cref{lem:tn}(iii) $\Lambda''(t)=\sigma^2W(\beta-t\sigma)$, where $W(x)=1-xh(x)-h(x)^2$ is the variance of a standard Gaussian cut at $x$. Differentiating the cut moments gives $W'(x)=h(x)\big[(x-M)^2-W(x)\big]$ with $M=-h(x)$. The ratio $(x-M)^2/W(x)$ is always above 1: it is the squared distance from the mean to the end point of a cut Gaussian, in units of its standard deviation, and this distance increases strictly from 1 to $\infty$ in $x$ \citep{dowson1973}. So $W'>0$ and $\Lambda''$ decreases strictly in $t$. Hence $\Lambda(1)=m+\int_0^1(1-t)\Lambda''(t)\,dt$ lies strictly between $m$ and $m+w/2$, and $\Lambda'(1)-\Lambda'(0)$ lies strictly between $0$ and $w$. These are the three statements; the last one uses \Cref{lem:reg}. The first-order error is Jensen's inequality and holds for any sample, selected or not.
\end{proof}

One might also think of putting the mean $\mu'$ and the variance $\sigma'^2$ of the skipped tokens directly into \eqref{eq:mass}. This applies the cut twice and makes the weight too small. For $\sigma$ between 1 and 5 and cuts between 1.5 and 3 standard deviations, it gives 0.67 to 0.99 times the true weight.

\paragraph{Two sources of error} An index that is not perfect misses some tokens that score above the cut. The next statement separates their part of the error from that of the estimate.
\begin{proposition}[Two sources of error]\label{prop:anyread}
Let $D=Z_{\rm read}+Z_{\rm skip}$ be the total weight. Among the skipped tokens, let $Z_{<}$ and $b_{<}$ be the weight and the average value of those that score below the cut $c$, and $Z_{\rm miss}$ and $b_{\rm miss}$ the same for those that the index missed, which score $c$ or more. The output $\hat o$ with a tail token $(\hat Z,\hat b)$ satisfies
\begin{equation*}
\hat o-o=\underbrace{\frac{1}{D}\Big\{\big[\hat Z\,\hat b-Z_{<}b_{<}\big]-\hat o\,\big[\hat Z-Z_{<}\big]\Big\}}_{\text{error of the estimate below the cut}}\;-\;\underbrace{\frac{Z_{\rm miss}}{D}\,\big(b_{\rm miss}-\hat o\big)}_{\text{strong tokens that the index missed}} .
\end{equation*}
\end{proposition}
\begin{proof}
For any two ratios, $\hat N/\hat D-N/D=\tfrac1D\big[(\hat N-N)-\tfrac{\hat N}{\hat D}(\hat D-D)\big]$. Let $N$ and $D$ be the numerator and the denominator of the dense output, and $\hat N$ and $\hat D$ those of the output with the tail token. No \emph{far} token that was read scores below $c$, and the first tokens and the recent window appear in both outputs. So the numerators differ by $\hat Z\hat b-Z_{<}b_{<}-Z_{\rm miss}b_{\rm miss}$ and the denominators by $\hat Z-Z_{<}-Z_{\rm miss}$. Substituting and collecting terms gives the statement.
\end{proof}

\FloatBarrier
\section{More on the method}\label{app:method}\nopagebreak

\subsection{Do real scores follow a bell curve?}\label{app:heads}

\begin{figure}[!htb]
\centering
\includegraphics[scale=1,alt={Eight small plots of the attention weight by score, one for each head, with our estimate below the cut.}]{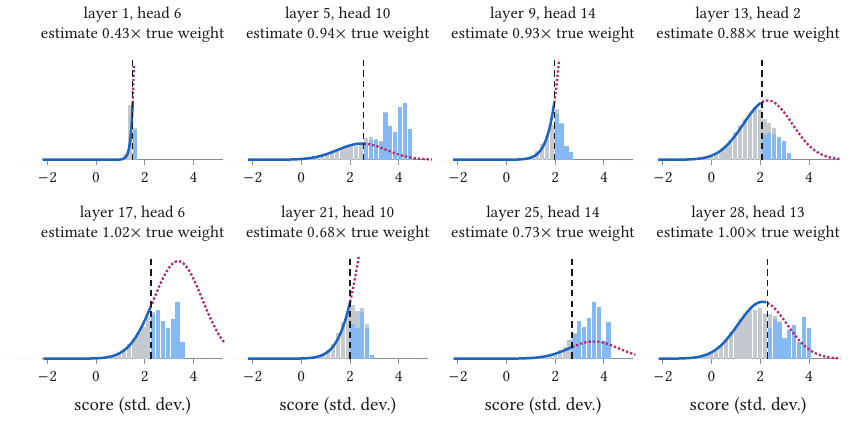}\plotskip
\caption{\textbf{Eight heads, fixed in advance.} Attention weight of the far tokens by score, as in \Cref{fig:idea}c: skipped (gray), read (light blue), our estimate (dark blue, up to the cut) and the same curve without the cut (dotted). Qwen3-1.7B, one query near the end of a development book of 32,000 tokens. The height shows the share of the weight; its scale differs between the heads. In heads with a large variance, almost all of the dotted curve lies outside the plot.}
\label{fig:heads}
\end{figure}

\Cref{fig:heads} shows eight heads of Qwen3-1.7B. We fixed the layers and the heads before we looked at them. Below the cut, the curve follows the attention weight of the skipped tokens: in five of them our estimate is within 12\% of the true weight, and the worst one is 0.43 times the true weight. Above the cut the curve often does not fit at all. In most heads it promises far more weight there than the tokens really have, because the highest scores are lower than those of a perfect bell curve; in some heads it promises less. For the tail token this does not matter, because it uses only the part below the cut. For an estimate without the cut it is fatal: in these eight heads its weight is 1.7 times the true one at best, and more than $10^{24}$ times at worst.

The head of \Cref{fig:idea} was also chosen by a rule. It is layer 19, head 8 of Qwen3-1.7B, near the end of a book. Among the heads whose skipped tokens hold at least 10\% of the attention weight of the head, it is the one whose estimated weight has an error, on a logarithmic scale, that is closest to the median error of all heads of the model for this query. \Cref{tab:heads} summarizes all heads of two models.

\begin{table}[!htb]
\centering\small
\begin{tabular}{@{}lll@{}}
\toprule
 & Qwen3-1.7B & Qwen3-4B \\
\midrule
\multicolumn{3}{@{}l}{\emph{the skipped tokens}} \\
share of the attention weight of the head & 4.6\% {\scriptsize[0.3\%, 28\%]} & 4.4\% {\scriptsize[0.5\%, 26\%]} \\
part of it on tokens that the index missed & 6.3\% {\scriptsize[0.5\%, 24\%]} & 7.2\% {\scriptsize[0.8\%, 24\%]} \\
\addlinespace[2pt]
\multicolumn{3}{@{}l}{\emph{the bell curve and the cut}} \\
spread $\sigma$ of the scores & 3.1 {\scriptsize[2.2, 5.9]} & 3.1 {\scriptsize[2.2, 5.7]} \\
the cut, in units of $\sigma$ above the mean & 2.1 {\scriptsize[1.8, 2.4]} & 2.1 {\scriptsize[1.7, 2.4]} \\
factor $\Phi(\alpha)$ of the weight & 0.15 {\scriptsize[0.00, 0.50]} & 0.18 {\scriptsize[0.00, 0.51]} \\
factor $1-h(\alpha)/\sigma$ of the value & 0.50 {\scriptsize[0.28, 0.64]} & 0.52 {\scriptsize[0.27, 0.64]} \\
\addlinespace[2pt]
\multicolumn{3}{@{}l}{\emph{estimated weight, divided by the true weight}} \\
tail token & 0.87 {\scriptsize[0.65, 1.00]} & 0.87 {\scriptsize[0.64, 1.00]} \\
tail token, against the tokens below the cut only & 0.96 {\scriptsize[0.82, 1.05]} & 0.97 {\scriptsize[0.81, 1.04]} \\
without the factor $\Phi(\alpha)$ & 5.4 {\scriptsize[1.8, 25,000]} & 4.8 {\scriptsize[1.7, 16,000]} \\
$n'e^{\mu'}$ & 0.035 {\scriptsize[0.001, 0.16]} & 0.040 {\scriptsize[0.001, 0.16]} \\
\addlinespace[2pt]
\multicolumn{3}{@{}l}{\emph{error of the output of the head}} \\
plain top-$K$ & 5.7\% {\scriptsize[0.5\%, 24\%]} & 6.3\% {\scriptsize[0.8\%, 27\%]} \\
tail token & 1.4\% {\scriptsize[0.1\%, 7.6\%]} & 1.6\% {\scriptsize[0.2\%, 8.4\%]} \\
exact weight and value below the cut & 0.3\% {\scriptsize[0.0\%, 2.5\%]} & 0.5\% {\scriptsize[0.0\%, 3.2\%]} \\
perfect index and our tail token & 1.1\% {\scriptsize[0.1\%, 7.2\%]} & 1.1\% {\scriptsize[0.1\%, 7.4\%]} \\
perfect index, no tail token & 5.5\% {\scriptsize[0.4\%, 23\%]} & 5.9\% {\scriptsize[0.8\%, 26\%]} \\
share of cases in which the tail token makes it worse & 0.6\% & 0.7\% \\
\bottomrule
\end{tabular}
\caption{\textbf{What individual heads look like.} Median over all heads and queries, and in brackets the range from the 10\% to the 90\% quantile (four development books of 32,000 tokens, $K=256$; 3.7 million pairs of head and query for Qwen3-1.7B). The error of the output is relative to the norm of the exact output.}
\label{tab:heads}
\end{table}

\subsection{Statistics of all far tokens or of the skipped ones?}\label{app:parent}

The bell curve of \Cref{sec:closed} describes the far tokens before the selection. There are two ways to obtain it. One can take the mean and the variance over all far tokens, as we do. Or one can take them over the skipped tokens only, by subtracting the tokens that were read from the sums, and then solve for the bell curve whose cut version has exactly this mean and variance. Such a curve exists and is unique if the mean lies more than one standard deviation below the cut \citep{dowson1973}. If scores and values followed the model exactly, both ways would agree.

They differ because real scores are not exactly a bell curve and real values are not exactly linear in the score. We analyzed the second cause. If the values follow a parabola instead of a straight line, both ways make an error. For the spreads and cuts that we see on real heads ($\sigma$ between 1 and 6, a cut between 1.5 and 3 standard deviations; 90--91\% of all heads and queries of \Cref{sec:fit}), the first way makes the smaller error. The released code checks this numerically. Complete models confirm it. In a test at 8,000 tokens with a perfect index and the low-rank form of \Cref{app:lowrank}, the statistics of all far tokens gave the lower KL divergence in all 27 cases (three models, three kinds of text, three budgets).

\subsection{When whole pages are read}\label{app:anyread}

The method assumes that the tokens that were read are the strongest ones. When whole pages are read, most of them are weak, and the score of the weakest one says little. One can still use the idea with a different cut. Fix a rank $K_t$ in advance and let $c$ be the $K_t$-th highest score among the tokens that were read. The formulas then estimate the weight $\hat Z(c)$ and the value $\hat b(c)$ of \emph{all} far tokens below $c$, read or not. The weak tokens that were read are known exactly and are taken out:
\begin{equation}\label{eq:anyread}
\hat o=\frac{Z_{\rm read}\,a+\hat Z(c)\,\hat b(c)-N_{\rm weak}}{Z_{\rm read}+\hat Z(c)-Z_{\rm weak}}\qquad\text{if }\hat Z(c)>Z_{\rm weak},
\end{equation}
where $Z_{\rm weak}$ and $N_{\rm weak}$ are the total weight and the weighted sum of values of the read tokens below $c$; otherwise no tail token is added. The weak read tokens cancel in \eqref{eq:anyread}, so the output depends on the read set only through its tokens above the cut, and the error has the two parts of \Cref{prop:anyread}.

This was a small additional test, with the low-rank form of \Cref{app:lowrank}, on the eight books of the main test at 32,000 tokens. Quest read 8,192 tokens, and the cut was the 512th highest score among them. The tail token divided the KL divergence of Quest by 1.22 on Qwen3-1.7B, with a gain on all eight books. On Qwen3-4B it did not help: it was better on five of eight books, but 2\% worse on average. Pages miss many strong tokens, and those are the part that no tail token can repair.

\subsection{A cheaper way to store the statistics}\label{app:lowrank}

A cheaper variant of the tail token, the \emph{low-rank form}, keeps the sums not as two $d\times d$ matrices, but only on $8+8$ fixed directions for each query head, which are chosen as in \Cref{prop:probes}. It needs calibration, and on the same selected tokens it is 1.1--1.5 times as far from the dense model as the method of this paper. Four results come only from this form: the 27 cases in \Cref{app:parent}, the test with whole pages in \Cref{app:anyread}, the check on RULER prompts in \Cref{app:reference}, and the test at 8,000 tokens in \Cref{app:short}. The formula of RetroInferV2 in \Cref{app:ruler} also uses its sums.

\FloatBarrier
\section{The index and the kernels}\label{app:kernels}\nopagebreak

\subsection{The index}\label{app:index}

For each query head, every far token stores a short key: its key projected onto $d/8$ fixed directions, that is, 8 numbers for $d=64$ and 16 for $d=128$. For Granite, which has $d=64$, we store 16, because the version of our kernel for 8 numbers turned out to be slow. The directions are those of \Cref{prop:probes} below, with $Q$ the second moment of the queries of the head and $G$ the covariance of its keys. Both are measured on four calibration documents (books, articles or code) that belong to no test: $Q$ on the queries of the second half of each document, and $G$ on the keys of its far tokens. The short keys take $g/8$ of the memory of the keys, where $g$ is the number of query heads that share a key--value head ($g/4$ for Granite).

A query is compared with all short keys. The far tokens are split into blocks of 1,024, and each block keeps its best entries: four times its fair share of the $4\times K$ candidates, rounded up to a power of two. From this pool the best $4\times K$ candidates are taken, their exact scores are computed, and the best $K$ are read. Like dense attention, the scan takes longer when the context grows. Dense attention reads the keys and the values, which the $g$ query heads share; the scan reads only the short keys, but a set of them for each query head. So it reads $g/16$ of the numbers that dense attention reads ($g/8$ for Granite). On the four development books of \Cref{sec:fit} (Qwen3-1.7B, 32,000 tokens, $K=256$), which were not used for the directions, the index reads 92\% of the 128 strongest and 88\% of the 256 strongest far tokens. Quest with 4,096 tokens, which takes about as long, reads 85\% and 81\% of them. On Qwen3-4B the index reads 92\% and 87\%.

\begin{proposition}[Best fixed directions]\label{prop:probes}
Let $Q=\E[qq^\top]$ over the queries of a head and let $G$ be a positive semidefinite $d\times d$ matrix, for instance the covariance of the keys. Let $L=G^{1/2}$, $R=Q^{1/2}$, and let $LR=AS B^\top$ be a singular value decomposition with singular values $\varsigma_1\ge\varsigma_2\ge\cdots$. Over all pairs of $d\times r$ matrices $U,H$,
\[
\min_{U,H}\operatorname{tr}\!\big(G(I-UH^\top)Q(I-UH^\top)^\top\big)=\sum_{i>r}\varsigma_i^2 ,
\]
attained, if $\varsigma_r>0$, by $U=RB_rS_r^{-1}$ and $H=LA_r$, for which $H^\top U=I_r$. Here $A_r$ and $B_r$ are the first $r$ columns of $A$ and $B$, and $S_r$ is the diagonal matrix of $\varsigma_1,\dots,\varsigma_r$.
\end{proposition}
\begin{proof}
The objective is $\|L(I-UH^\top)R\|_F^2=\|LR-(LU)(H^\top R)\|_F^2$, and $(LU)(H^\top R)$ has rank at most $r$. By the Eckart--Young theorem \citep{eckart1936} the minimum is at least $\sum_{i>r}\varsigma_i^2$. The stated pair attains it: $LU=LRB_rS_r^{-1}=A_r$ and $H^\top R=A_r^\top LR=S_rB_r^\top$, so $LUH^\top R=A_rS_rB_r^\top$; also $H^\top U=A_r^\top LRB_rS_r^{-1}=I_r$.
\end{proof}
This is reduced-rank regression \citep{izenman1975}. With $G$ the covariance of the keys it says how to store a key in $r$ numbers so that its score can be approximated best: store $U^\top k$, and approximate the varying part of $q^\top k$ by $(H^\top q)^\top(U^\top k)$.

\subsection{The kernels}

One decoding step of one layer runs as eight Triton kernels \citep{triton2019} on 16-bit caches. They form five stages:
\begin{enumerate}
\item \emph{Statistics.} The token that has left the recent window gets its short key and is added to the running sums. The parts of $\mu$, $\sigma^2$, $\vbar$ and $\kappa$ that depend on the query are computed in the same pass.
\item \emph{Scan.} The short keys are scored, and every block keeps its best entries. No sorting is needed: the threshold of a block is found by bisection, and the survivors are packed with a prefix sum.
\item \emph{Candidates.} The best $4\times K$ entries of the pool, their exact scores, and the best $K$ of those.
\item \emph{Attention} over the first tokens, the window and the $K$ tokens, in 32-bit arithmetic.
\item \emph{Merge.} The partial results are merged with the tail token. $\log\Phi(\alpha)$ and $h(\alpha)$ are computed with a numerically stable routine.
\end{enumerate}
Quest uses the same structure: page bounds with a local selection, then attention over the first tokens, the window and the chosen pages, which are chosen for every query head. Dense attention is a split-$K$ kernel in the style of FlashAttention-2 \citep{flash2} that uses 85\% of the memory bandwidth of the card. All times are medians of 30 replays of a CUDA graph over 8 layers. The comparisons use times that were fixed before the tests. A later measurement of all methods in one session gives the same times within 2.8\%, and changes the factors of Quest in \Cref{tab:main} by at most 4.0\%. When a new prompt arrives, building the short keys and the sums takes 0.5--1.9\% of the time that the dense model needs to process it (all four models, 32,000 or 64,000 tokens).

\subsection{KL divergence and time come from two implementations}\label{app:reference}

All KL divergences and task results come from a reference implementation in PyTorch. It uses the same directions and the same stages of selection as the kernels, but 32-bit arithmetic, while the kernels store keys, values and short keys in 16 bits, and exact sorting where the kernels use bisection. It processes the queries of a document in blocks of 64 to 256 and fixes the far region once per block. The recent window of a query therefore has 512 tokens plus its position in the block, while the kernels use exactly 512. This small advantage is the same for all methods. In the task tests and in \Cref{app:fixed} the far region is fixed only once, at the end of the context: every token of the question and of the answer is read exactly, again with all methods. The kernels were checked against 64-bit references on random inputs, and a whole decoding step with dense attention was checked against the Hugging Face model.

To see whether the kernels compute the same thing on real text, we ran them as the attention of every layer of Qwen3-1.7B on two development books: 17,152 tokens processed exactly, then 4,096 decoded positions (\Cref{tab:kernelkl}). The directions of the index come from two other development books. Compared with exact 32-bit attention, the dense kernel alone has a KL divergence of 0.0015--0.0017. This is the price of fast 16-bit products: as is usual, it rounds the attention weights to 16 bits before it multiplies them with the values. The sparse kernels read few tokens and keep 32 bits here. The KL divergences of the sparse kernels are 0.99--1.04 times those of the reference implementation on the same positions, and the order of the methods is the same. On 104 development prompts of RULER with Qwen3-4B, kernels and reference implementation were equally accurate on 93--96\% of the prompts, but they wrote exactly the same text only on 75--83\%. With greedy decoding, small rounding differences can change a long answer: two implementations of the dense model itself gave the same text on 83\% of these prompts. A rerun of the same code gives the same answers.

\begin{table}[!htb]
\centering\small
\begin{tabular}{lrrrr}
\toprule
 & \multicolumn{2}{c}{book 1} & \multicolumn{2}{c}{book 2} \\ \cmidrule(lr){2-3}\cmidrule(lr){4-5}
method & kernels & reference & kernels & reference \\
\midrule
dense attention & 0.00149 & -- & 0.00168 & -- \\
plain top-$K$, $K=256$ & 0.01764 & 0.01701 & 0.03249 & 0.03136 \\
tail token & 0.00452 & 0.00437 & 0.00760 & 0.00749 \\
Quest, 4,096 tokens & 0.00789 & 0.00793 & 0.01274 & 0.01255 \\
\bottomrule
\end{tabular}
\caption{\textbf{The kernels against the reference implementation.} KL divergence from the same model with exact 32-bit attention, on 4,096 decoded positions of each of two development books (Qwen3-1.7B). ``Kernels'': the GPU kernels as the attention of every layer. ``Reference'': the implementation that gives all KL divergences and task results of the paper.}
\label{tab:kernelkl}
\end{table}

\subsection{Practical details}\label{app:recipe}

These points are easy to get wrong when one adds the tail token to a decoder.
\begin{itemize}
\item \emph{Scale.} The query must contain the scale factor of the softmax before the statistics are computed, because the variance grows with its square. The factor is $1/\sqrt d$ in Qwen3, but Granite uses $1/64$ for $d=64$.
\item \emph{The two functions of $\alpha$.} $\Phi(\alpha)$ itself underflows when $\alpha$ is strongly negative. One computes $L=\log\Phi(\alpha)$ directly, for example with the function \texttt{log\_ndtr} of PyTorch or SciPy, and then $h(\alpha)=\exp(-\alpha^2/2-\tfrac12\log 2\pi-L)$.
\item \emph{Running sums.} We keep plain sums in 32-bit numbers, not centered moments. For Qwen3-4B they take 38~MB per sequence, at any length.
\item \emph{Copies.} All keys enter the sums and the index after the position encoding. There is one copy of the sums for each key--value head, and one set of short keys for each query head.
\item \emph{Guards.} We bound $\sigma^2$ from below by $10^{-10}$, and leave the tail token out if its weight is not a finite number. Sparse decoding starts when there are at least $8K$ far tokens; before that, dense attention is faster anyway.
\end{itemize}

\FloatBarrier
\section{How the tests were planned}\label{app:protocol}

\paragraph{The log} Before each test we wrote an entry into a log: the methods and their budgets, the test documents, the rule for success, and a numerical forecast. A \emph{statement} is one claim of the form ``method A is closer to the dense model than method B in these settings''. It holds only if it is true in \emph{every} setting that it names. Success is judged by the ratio of the mean KL divergences, or by the difference of the mean accuracies, and not by the interval. We tested many statements and did not correct the intervals for this.

\paragraph{The count} For the method of this paper, including its low-rank form (\Cref{app:lowrank}), 84 of 86 statements held. The ones that failed are a comparison with Quest at 8,000 tokens (\Cref{app:short}), and the comparison with 1,024 selected tokens on source code (\Cref{app:books}). Of the 86 statements, 26 were tested on documents that we had already used with the same model, either with the low-rank form or with other formulas, so their outcome was easier to foresee. Some books were read by more than one model. Of 60 statements about earlier versions of the method, 29 did not hold; \Cref{app:negative} says what we learned from them. Test results made us look for a better form several times, so the sequence as a whole was adapted to what earlier tests had shown. The form itself was always chosen on development documents, which are disjoint from the test documents. Numbers about which we had written no statement, for example those of single RULER tasks, are not part of the count.

\paragraph{Time stamps and deviations} The log is kept by the author and is not part of the released code. It records every change that was made before a test, every deviation that we found later, and every statement that failed. Since the morning of December 20, 2026, a fingerprint of the log has also been sent to public time-stamping services before each test, so that the age of these entries can be proven; for the earlier entries there are only our own time stamps. One deviation should be mentioned here. In the test at 8,000 tokens (\Cref{tab:short}), one budget of Quest was missing by mistake. We ran it after the first evaluation, on the same documents; the comparisons with Quest on SmolLM2 depend on it.

\paragraph{Documents} A document of the main tests is one book without its first 20,000 characters. Single articles and source files are too short for these tests. We therefore join consecutive ones until the document is long enough, so much of its far context belongs to other articles or other files.

\paragraph{Scored positions} Our method and plain top-$K$ start as soon as there are $8K$ far tokens, Quest as soon as there are as many far tokens as it may read. Before that, attention is dense. The KL divergence is measured on the later part of each document: positions 17,152 to 32,766 at 32,000 tokens, and 49,152 to 65,534 at 64,000 tokens.

\paragraph{Intervals} The intervals are bootstrap intervals over the documents of a row. With only eight documents such intervals come out somewhat too narrow. The number of documents on which a method is ahead, which we give next to them, does not have this problem.

\FloatBarrier
\section{Further results}\label{app:results}\nopagebreak

\subsection{The main results in numbers}\label{app:books}

\Cref{tab:headline} compares our method with plain top-$K$ at four times as many selected tokens. \Cref{tab:books} gives the numbers behind \Cref{fig:frontier} and \Cref{tab:main} with their intervals, and adds the comparison with plain top-$K$ on the same selected tokens. All methods in a row were run on the same eight documents. Qwen3-4B and 8B have heads of the same number and size, so one measurement of time serves both.

\begin{table}[!htb]
\centering\small
\begin{tabular}{@{}lrrlrr@{}}
\toprule
 & perplexity of & & KL of plain & its extra & ours is \\
model, context & the dense model & our KL & top-1,024 / ours & time & closer on \\
\midrule
Qwen3-1.7B, 32k & 12.0 & 0.00485 & 2.09 {\scriptsize[1.82, 2.42]} & +56\% & 8 of 8 \\
Qwen3-4B, 32k & 10.2 & 0.00480 & 1.98 {\scriptsize[1.81, 2.18]} & +54\% & 8 of 8 \\
Qwen3-8B, 32k & 8.2 & 0.00632 & 1.38 {\scriptsize[1.24, 1.51]} & +54\% & 8 of 8 \\
Qwen3-1.7B, 64k & 12.8 & 0.01505 & 1.77 {\scriptsize[1.49, 2.00]} & +48\% & 8 of 8 \\
Granite-3.3-2B, 64k & 6.0 & 0.00409 & 2.52 {\scriptsize[2.19, 2.87]} & +33\% & 8 of 8 \\
\addlinespace[2pt]
Qwen3-1.7B, 32k, articles & 4.8 & 0.00445 & 1.12 {\scriptsize[0.98, 1.26]} & +56\% & 5 of 8 \\
Qwen3-1.7B, 32k, source code & 2.3 & 0.00226 & 0.86 {\scriptsize[0.72, 1.00]} & +56\% & 2 of 8 \\
\bottomrule
\end{tabular}
\caption{\textbf{256 tokens and the tail token against 1,024 tokens without it.} KL divergence of plain top-1,024 divided by ours, with a 95\% interval; the extra time of its attention layer; and the number of documents on which our method is closer to the dense model.}
\label{tab:headline}
\end{table}

\begin{table}[!htb]
\centering\small
\resizebox{\linewidth}{!}{\begin{tabular}{@{}lrrrllll@{}}
\toprule
 & & & & \multicolumn{2}{c}{in the same time} & same tokens & closer than \\
\cmidrule(lr){5-6}
model, context & $K$ & \us{} per layer & our KL & Quest & plain top-$K$ & plain top-$K$ & Quest on \\
\midrule
Qwen3-1.7B, 32k & 256 & 75.4 & 0.00485 & 2.11 {\scriptsize[1.93, 2.35]} & 5.30 {\scriptsize[4.73, 6.07]} & 6.60 {\scriptsize[5.93, 7.51]} & 8 of 8 \\
 & 512 & 90.4 & 0.00193 & 3.55 {\scriptsize[3.22, 3.95]} & 8.88 {\scriptsize[7.84, 10.2]} & 10.1 {\scriptsize[8.90, 11.6]} & 8 of 8 \\
Qwen3-4B, 32k & 256 & 102.8 & 0.00480 & 2.57 {\scriptsize[2.41, 2.71]} & 4.59 {\scriptsize[4.33, 4.87]} & 5.36 {\scriptsize[5.08, 5.67]} & 8 of 8 \\
 & 512 & 123.8 & 0.00267 & 3.24 {\scriptsize[2.89, 3.54]} & 5.57 {\scriptsize[5.02, 6.13]} & 6.17 {\scriptsize[5.57, 6.78]} & 8 of 8 \\
Qwen3-8B, 32k & 256 & 102.8 & 0.00632 & 2.05 {\scriptsize[1.81, 2.25]} & 3.11 {\scriptsize[2.77, 3.45]} & 3.65 {\scriptsize[3.24, 4.05]} & 8 of 8 \\
 & 512 & 123.8 & 0.00371 & 2.55 {\scriptsize[2.25, 2.83]} & 3.58 {\scriptsize[3.17, 4.04]} & 3.94 {\scriptsize[3.48, 4.47]} & 8 of 8 \\
Qwen3-1.7B, 64k & 256 & 93.7 & 0.01505 & 2.77 {\scriptsize[2.38, 3.07]} & 4.08 {\scriptsize[3.43, 4.59]} & 4.83 {\scriptsize[4.06, 5.44]} & 8 of 8 \\
 & 512 & 109.6 & 0.00734 & 4.20 {\scriptsize[3.66, 4.68]} & 5.64 {\scriptsize[4.82, 6.38]} & 6.22 {\scriptsize[5.32, 7.03]} & 8 of 8 \\
Granite-3.3-2B, 64k & 256 & 134.1 & 0.00409 & 1.62 {\scriptsize[1.26, 2.01]} & 5.68 {\scriptsize[5.06, 6.43]} & 6.87 {\scriptsize[6.13, 7.79]} & 7 of 8 \\
 & 512 & 149.0 & 0.00180 & 2.80 {\scriptsize[2.28, 3.33]} & 8.91 {\scriptsize[7.73, 10.5]} & 9.67 {\scriptsize[8.38, 11.4]} & 8 of 8 \\
\addlinespace[2pt]
Qwen3-1.7B, 32k, articles & 256 & 75.4 & 0.00445 & 1.35 {\scriptsize[1.21, 1.51]} & 3.28 {\scriptsize[2.98, 3.57]} & 4.20 {\scriptsize[3.83, 4.55]} & 8 of 8 \\
Qwen3-1.7B, 32k, source code & 256 & 75.4 & 0.00226 & 1.16 {\scriptsize[1.04, 1.28]} & 2.56 {\scriptsize[2.23, 2.87]} & 3.30 {\scriptsize[2.89, 3.67]} & 6 of 8 \\
\bottomrule
\end{tabular}}
\caption{\textbf{The main results in numbers.} Quest and plain top-$K$: their KL divergence divided by ours, with a 95\% interval; above 1 means that ours is closer to the dense model. ``In the same time'': the competitor is interpolated at exactly our decoding time. ``Same tokens'': plain top-$K$ with the same $K$ tokens. Last column: number of documents on which ours is closer than Quest.}
\label{tab:books}
\end{table}

\subsection{Other ways to read the same comparisons}\label{app:robust}

A ratio of two averages can depend on a single document, and an interpolation can depend on its rule. \Cref{tab:robust} therefore reads the comparison with Quest in six other ways.

\begin{table}[!htb]
\centering\small
\resizebox{\linewidth}{!}{\begin{tabular}{@{}lrrrrrrlr@{}}
\toprule
 & & main & geometric & smallest & linear & power & next larger budget & real \\
model, context & $K$ & result & mean & of 8 & in KL & law & of Quest & keys \\
\midrule
Qwen3-1.7B, 32k & 256 & 2.11 & 2.17 & 1.70 & 2.19 & 2.06 & 0.78 (+49\% time) & 1.90 \\
 & 512 & 3.55 & 3.62 & 2.69 & 4.07 & 3.34 & 1.96 (+25\% time) & 3.31 \\
Qwen3-4B, 32k & 256 & 2.57 & 2.52 & 2.14 & 2.73 & 2.49 & 1.96 (+14\% time) & 2.26 \\
 & 512 & 3.24 & 3.16 & 2.24 & 3.33 & 3.18 & 1.40 (+52\% time) & 3.10 \\
Qwen3-8B, 32k & 256 & 2.05 & 2.01 & 1.37 & 2.15 & 1.99 & 1.60 (+14\% time) & 1.82 \\
 & 512 & 2.55 & 2.51 & 1.74 & 2.59 & 2.50 & 1.28 (+52\% time) & 2.45 \\
Qwen3-1.7B, 64k & 256 & 2.77 & 2.78 & 1.75 & 2.86 & 2.71 & 1.48 (+36\% time) & 2.62 \\
 & 512 & 4.20 & 4.22 & 2.78 & 4.51 & 4.06 & 3.03 (+16\% time) & 4.05 \\
Granite-3.3-2B, 64k & 256 & 1.62 & 1.49 & 0.96 & 1.79 & 1.54 & 0.63 (+39\% time) & 1.41 \\
 & 512 & 2.80 & 2.64 & 1.81 & 3.31 & 2.62 & 1.43 (+25\% time) & 2.49 \\
\addlinespace[2pt]
Qwen3-1.7B, articles, 32k & 256 & 1.35 & 1.35 & 1.04 & 1.42 & 1.32 & 0.41 (+49\% time) & 1.20 \\
Qwen3-1.7B, source code, 32k & 256 & 1.16 & 1.17 & 0.89 & 1.23 & 1.13 & 0.33 (+49\% time) & 1.02 \\
\bottomrule
\end{tabular}}
\caption{\textbf{Six other readings of the comparison with Quest.} All entries are KL divergences of Quest divided by ours. \emph{Main result}: ratio of the means over eight documents, with Quest interpolated at our time on a logarithmic scale. \emph{Geometric mean} and \emph{smallest}: of the ratios of the single documents. \emph{Linear in KL}: interpolation on a linear scale. \emph{Power law}: with a logarithmic scale for the time as well. \emph{Next larger budget}: Quest at its first budget that takes at least our time, with the extra time that it takes. \emph{Real keys}: times measured on the keys and values of real prompts instead of random ones.}
\label{tab:robust}
\end{table}

In nine of the ten comparisons our method is closer to the dense model on all eight books, in the other one on seven. Interpolating on a linear scale makes every ratio larger, a power law makes them up to 7\% smaller. With times measured on real keys and values, the ratios on books are 4--13\% smaller, because Quest's kernel gains a little more speed from them than ours. In two of the five settings the next larger budget of Quest is closer to the dense model than our method with $K=256$, but it takes 39\% and 49\% more time. Our method with $K=512$ is then faster and closer again. On articles and source code, too, the next larger budget of Quest is closer to the dense model than our method with $K=256$.

\subsection{Two improvements of Quest}\label{app:quest2}

Two changes might help Quest. A page that is skipped as a whole is a complete group, so one can add one summary token for each such page. Or one can make the pages smaller, for a finer selection. Both double the memory of Quest. \Cref{tab:quest2} gives the results. In the first variant, every far page that is not read enters the softmax as one token with the weight $n_p\,e^{q^\top\bar k_p}$ and the value $\vbar_p$, where $\bar k_p$ and $\vbar_p$ are the mean key and the mean value of its $n_p$ tokens. We charge it the time of Quest plus the time that dense attention takes for as many tokens as there are pages. A real kernel needs more, so this favors Quest. (A summary that also uses the variance of every coordinate of the keys broke down in development.) The times of the second variant, with pages of 8 tokens, are measured. When Quest reads the same number of tokens, the summaries bring it closer to the dense model; smaller pages do so on Qwen3-4B, but hardly on Qwen3-1.7B. But both changes also cost time, and this cancels the gain: in the time of our method, neither variant comes closer than Quest as published.

\begin{table}[!htb]
\centering\small
\resizebox{\linewidth}{!}{\begin{tabular}{@{}llrlll@{}}
\toprule
 & & memory, & KL at our & at the same budget, & ours is \\
model & variant of Quest & \% of the keys & time / ours & KL / KL of Quest & closer on \\
\midrule
Qwen3-1.7B & pages of 16 tokens, as published & 12.5 & 2.11 {\scriptsize[1.93, 2.35]} & 1 & 8 of 8 \\
 & with a summary of every skipped page & 25 & 2.36 {\scriptsize[2.18, 2.57]} & 0.82 and 0.78 & 8 of 8 \\
 & pages of 8 tokens & 25 & 3.56 {\scriptsize[3.01, 4.38]} & 1.00 and 0.94 & 8 of 8 \\
\addlinespace[2pt]
Qwen3-4B & pages of 16 tokens, as published & 12.5 & 2.57 {\scriptsize[2.41, 2.71]} & 1 & 8 of 8 \\
 & with a summary of every skipped page & 25 & 2.79 {\scriptsize[2.61, 2.94]} & 0.91 and 0.86 & 8 of 8 \\
 & pages of 8 tokens & 25 & 3.13 {\scriptsize[2.96, 3.33]} & 0.82 and 0.83 & 8 of 8 \\
\bottomrule
\end{tabular}}
\caption{\textbf{Two ways to improve Quest} (books, 32,000 tokens, the books of \Cref{tab:books}). KL divergence of the variant, interpolated at our time with $K=256$, divided by ours; and its KL divergence divided by that of Quest as published, when both read 2,048 and 4,096 tokens.}
\label{tab:quest2}
\end{table}

\subsection{Exact numbers and a perfect index}\label{app:perfect}

\Cref{tab:perfect} gives the numbers of \Cref{fig:perfect}. All runs use the books of \Cref{tab:books}. ``Exact weight and value below the cut'' are those of the skipped tokens that score below the cut. The strong tokens that the index missed are left out; their loss is the only error that remains. The perfect index reads the 256 far tokens with the highest exact scores. We also compared the two indexes without a tail token for 1,024 tokens, in three of our settings (Qwen3-1.7B with 32,000 and 64,000 tokens, Qwen3-4B with 32,000). There the perfect index is 1.03--1.10 times as far from the dense model as our imperfect one, and it is the worse one on 22 of 24 books. The same happens after a densely processed prompt (1.25 times as far, $K=256$, two development books of Qwen3-1.7B).

\begin{table}[!htb]
\centering\small
\begin{tabular}{@{}llll@{}}
\toprule
index & tail token & Qwen3-1.7B & Qwen3-4B \\
\midrule
ours & none (plain top-$K$) & 6.60 {\scriptsize[5.93, 7.51]} & 5.36 {\scriptsize[5.08, 5.67]} \\
perfect & none & 8.32 {\scriptsize[6.87, 10.3]} & 6.44 {\scriptsize[5.74, 7.21]} \\
\addlinespace[2pt]
\textbf{ours} & \textbf{ours} & \textbf{1} & \textbf{1} \\
ours & exact weight below the cut, our value & 1.12 {\scriptsize[1.09, 1.15]} & -- \\
ours & exact weight and value below the cut & 0.86 {\scriptsize[0.80, 0.93]} & 0.86 {\scriptsize[0.83, 0.91]} \\
perfect & ours & 0.62 {\scriptsize[0.56, 0.71]} & 0.63 {\scriptsize[0.59, 0.68]} \\
perfect & exact weight and value below the cut & 0 (dense attention) & 0 (dense attention) \\
\bottomrule
\end{tabular}
\caption{\textbf{One part repaired at a time} (books, 32,000 tokens, $K=256$). KL divergence divided by that of our method, with a 95\% interval.}
\label{tab:perfect}
\end{table}

\paragraph{Why the two gains do not add up} On two development books we also ran the opposite repair: the missed tokens are added back exactly, at the same cut, and the tail token is that of our formulas. Then only the error of the formulas is left, and the KL divergence is 0.48 times ours. If only the loss of the missed tokens is left, it is 0.86 times ours on the same books. Together this is more than 1, so in the prediction the two errors do less harm together than the sum of both.

\paragraph{One step and many steps} \Cref{tab:steps} compares the same runs in two ways, at the last 1,024 positions of two development books. ``Each step on its own'': the keys and values of all earlier tokens are those of the dense model. ``Steps in a row'': the keys and values of the last 1,024 tokens come from the sparse model itself, as in real decoding. In a single step, most of our error is the error of the formulas, which is what remains with a perfect index. The loss of the missed tokens, which is what remains with exact numbers, is small. Over many steps this loss grows by a factor of 9.0, but the error of the formulas only by a factor of 2.3. Without a tail token, the perfect index is slightly better than ours in a single step and worse over many steps. We can say where the difference arises, but not yet why the feedback acts so differently on the two errors.

\begin{table}[!htb]
\centering\small
\begin{tabular}{@{}llrrr@{}}
\toprule
index & tail token & each step on its own & steps in a row & growth \\
\midrule
ours & none (plain top-$K$) & 16.87 & 38.41 & 2.3 \\
perfect & none & 16.31 & 44.17 & 2.7 \\
\addlinespace[2pt]
\textbf{ours} & \textbf{ours} & 2.58 & 6.89 & 2.7 \\
ours & exact weight and value below the cut & 0.60 & 5.44 & 9.0 \\
perfect & ours & 2.16 & 4.90 & 2.3 \\
\bottomrule
\end{tabular}
\caption{\textbf{One step and many steps} (Qwen3-1.7B, last 1,024 positions of two development books of 32,000 tokens, $K=256$). KL divergence in units of $10^{-3}$, and the factor by which it grows.}
\label{tab:steps}
\end{table}

\paragraph{A better weight alone does not help} An index that scans short keys has a rough score for every far token. One could add up these scores to estimate the weight, as SparQ does. We tested the best case: the exact weight below the cut, together with our value. The model was then 1.1 times as far from the dense model as with our own weight (Qwen3-1.7B). Our weight is typically a little too small. The exact weight is larger, and so the error of our value counts for more.

\paragraph{Exact numbers of all skipped tokens} One can also give the tail token the exact weight, or the exact average value, of \emph{all} skipped tokens, including those that the index missed. On Qwen3-1.7B, the exact value lowers the KL divergence to 0.29 times ours, because it now contains the values of the missed tokens. The exact weight raises it to 1.7 times ours: it includes the weight of the missed tokens, but our value is not theirs. With both, the output is that of dense attention, as \Cref{eq:dense} says.

\subsection{Several sequences at a time}\label{app:batch}

With one sequence at a time, a good part of the time of a sparse kernel is fixed overhead. With four sequences, more of the time goes into reading, and the picture is more favorable for all sparse methods (\Cref{tab:batch4}). With $K=256$ our attention layer is then 3.5 times as fast as dense attention at 32,000 tokens and 4.6 times at 64,000. In the same time, Quest is 4.1 and 3.5 times as far from the dense model.

\begin{table}[!htb]
\centering\small
\begin{tabular}{@{}rrrrl@{}}
\toprule
context & $K$ & \us{} per layer & speed vs dense & Quest in the same time \\
\midrule
32k & 256 & 174 & 3.5$\times$ & 4.08 {\scriptsize[3.81, 4.47]} \\
32k & 512 & 210 & 2.9$\times$ & 7.31 {\scriptsize[6.71, 8.02]} \\
64k & 256 & 264 & 4.6$\times$ & 3.53 {\scriptsize[3.04, 3.91]} \\
64k & 512 & 304 & 4.0$\times$ & 5.75 {\scriptsize[5.03, 6.37]} \\
\bottomrule
\end{tabular}
\caption{\textbf{Four sequences at a time} (Qwen3-1.7B): times measured with four sequences, KL divergences of the books of \Cref{tab:books}.}
\label{tab:batch4}
\end{table}

\subsection{The parts of the tail token in numbers}

\Cref{tab:ablation} gives the numbers of \Cref{fig:ablation} with their intervals. The eight books are not those of \Cref{tab:books}, so plain top-$K$ has slightly different factors here.

\begin{table}[!htb]
\centering\small
\resizebox{\linewidth}{!}{\begin{tabular}{@{}llll@{}}
\toprule
 & Qwen3-1.7B, $K=256$ & Qwen3-1.7B, $K=512$ & Qwen3-4B, $K=256$ \\
\midrule
our tail token & 1 \ (KL 0.00497) & 1 \ (KL 0.00182) & 1 \ (KL 0.00531) \\
\addlinespace[2pt]
\multicolumn{4}{@{}l}{\emph{our tail token without its corrections}} \\
value not corrected ($h=0$) & 2.98 {\scriptsize[2.67, 3.31]} & 4.72 {\scriptsize[4.02, 5.49]} & 2.19 {\scriptsize[2.11, 2.28]} \\
weight not corrected ($\Phi=1$) & 624 {\scriptsize[488, 768]} & 1,657 {\scriptsize[1,265, 2,066]} & 726 {\scriptsize[619, 842]} \\
neither corrected & 2,731 {\scriptsize[2,138, 3,362]} & 6,944 {\scriptsize[5,212, 8,839]} & 2,553 {\scriptsize[2,113, 3,014]} \\
mean value $\vbar$, no covariance term & 5.85 {\scriptsize[5.37, 6.52]} & 6.73 {\scriptsize[6.18, 7.39]} & 4.33 {\scriptsize[4.00, 4.70]} \\
\addlinespace[2pt]
\multicolumn{4}{@{}l}{\emph{published formulas}} \\
OpenAttention & 3.95 {\scriptsize[3.48, 4.38]} & 6.01 {\scriptsize[5.04, 6.98]} & 3.07 {\scriptsize[2.84, 3.32]} \\
MomentKV & 3.77 {\scriptsize[3.32, 4.17]} & 6.23 {\scriptsize[5.24, 7.22]} & 3.03 {\scriptsize[2.85, 3.25]} \\
Treecode Attention & 2.27 {\scriptsize[2.09, 2.47]} & 3.33 {\scriptsize[2.91, 3.80]} & 1.95 {\scriptsize[1.89, 2.00]} \\
RetroInferV2 & 3.51 {\scriptsize[3.25, 3.86]} & 4.56 {\scriptsize[4.12, 5.13]} & 2.74 {\scriptsize[2.42, 3.14]} \\
Iceberg & 2.69 {\scriptsize[2.53, 2.88]} & 3.73 {\scriptsize[3.34, 4.15]} & 1.98 {\scriptsize[1.82, 2.17]} \\
\addlinespace[2pt]
\multicolumn{4}{@{}l}{\emph{for comparison}} \\
textbook formula, $n'e^{\mu'+\sigma'^2/2}$ and $\vbar'+\kappa'$ & 2,499 {\scriptsize[1,932, 3,123]} & 5,498 {\scriptsize[3,939, 7,257]} & 1,931 {\scriptsize[1,682, 2,265]} \\
plain top-$K$, no extra token & 7.01 {\scriptsize[5.80, 8.12]} & 11.7 {\scriptsize[9.27, 14.3]} & 5.31 {\scriptsize[4.75, 5.89]} \\
\bottomrule
\end{tabular}}
\caption{\textbf{The numbers of \Cref{fig:ablation}.} KL divergence relative to the tail token, with 95\% intervals. All rows use the same selected tokens. The published formulas are those of \Cref{tab:formulas}, with the exact statistics of the skipped tokens.}
\label{tab:ablation}
\end{table}

\subsection{A fixed context, and TailM}\label{app:fixed}

TailM \citep{tailm2026} is built for one cached context: its numbers are fitted to the keys, values and queries of this context and are then used for the tokens that follow. We follow its authors with 4,096 sampled queries for each key--value head. \Cref{tab:fixed} gives the test. The first 32,511 tokens of a book are processed with dense attention and kept, and the next 256 tokens are decoded with the sparse method.

\begin{table}[!htb]
\centering\small
\begin{tabular}{@{}lrlllr@{}}
\toprule
 & & \multicolumn{2}{c}{on the same tokens} & in the same time & closer than \\
\cmidrule(lr){3-4}\cmidrule(lr){5-5}
model & our KL & plain top-$K$ & TailM & Quest & TailM on \\
\midrule
Qwen3-1.7B & 0.00739 & 3.66 {\scriptsize[3.19, 4.19]} & 0.86 {\scriptsize[0.80, 0.92]} & 1.97 {\scriptsize[1.72, 2.28]} & 2 of 16 \\
Qwen3-4B & 0.00480 & 4.84 {\scriptsize[4.38, 5.33]} & 1.01 {\scriptsize[0.93, 1.08]} & 3.19 {\scriptsize[2.82, 3.55]} & 8 of 16 \\
\bottomrule
\end{tabular}
\caption{\textbf{The 256 tokens after a fixed context} ($K=256$, 16 books). KL divergence of the competitor divided by ours; above 1 means that ours is closer to the dense model.}
\label{tab:fixed}
\end{table}

\subsection{A densely processed prompt, and RESA}\label{app:resa}

The main tests use sparse attention at every position after the first few thousand tokens. Papers on this subject often use another protocol: the prompt is processed with dense attention, and only the new tokens are decoded with the sparse method. \Cref{tab:resa} uses this protocol on eight other books: 17,152 tokens are processed with dense attention, the remaining 15,615 are decoded. Our own KL divergence in this test is 0.00450 with $K=256$ and 0.00182 with $K=512$.

The same test includes RESA \citep{resa2026}, a method that can be added to any sparse decoder. RESA estimates the skipped part from the average query of the prompt and subtracts the tokens that were read. It was designed for short answers after a long prompt, so this long continuation is not its best case. We gave it three advantages. It runs on Quest, its own partner, and is charged only Quest's time. Its estimate is extended at no cost to the tokens decoded so far. And the weight of its estimate was tuned on two development books. The tuning chose the smallest weight that we offered, $10^{-6}$: over the whole continuation, every weight made the result worse. Even with this weight, RESA on our index is worse than our index alone. A check on single heads of SmolLM2-1.7B, with the full weight 1, shows the problem: in one case out of a hundred, the estimate of the skipped weight was thousands of times too large. On the two development books, RESA with a weight of 0.1 did lower the KL divergence of Quest in the first 512 decoded tokens, by 5--7\%.

\begin{table}[!htb]
\centering\small
\begin{tabular}{@{}lllll@{}}
\toprule
competitor & compared & $K=256$ & $K=512$ & ours is closer on \\
\midrule
Quest with RESA & in the same time & 2.41 {\scriptsize[1.99, 2.85]} & 3.97 {\scriptsize[3.17, 4.86]} & 16 of 16 \\
Quest & in the same time & 2.34 {\scriptsize[1.97, 2.76]} & 3.89 {\scriptsize[3.14, 4.73]} & 16 of 16 \\
plain top-$K$ & in the same time & 5.29 {\scriptsize[4.56, 6.15]} & 9.11 {\scriptsize[7.59, 10.8]} & 16 of 16 \\
RESA on our index & on the same tokens & 9.32 {\scriptsize[5.84, 14.4]} & 17.0 {\scriptsize[8.99, 30.7]} & 16 of 16 \\
plain top-$K$ & on the same tokens & 6.42 {\scriptsize[5.56, 7.44]} & 10.2 {\scriptsize[8.55, 12.1]} & 16 of 16 \\
\bottomrule
\end{tabular}
\caption{\textbf{A densely processed prompt} (Qwen3-1.7B, 32,000 tokens, eight books). KL divergence of the competitor divided by ours, in the same time or on the same selected tokens. The last column counts eight books times two values of $K$.}
\label{tab:resa}
\end{table}

\subsection{Short contexts}\label{app:short}

\Cref{tab:short} compares the methods at 8,000 tokens, with four sequences at a time and the low-rank form of the tail token (\Cref{app:lowrank}). The first-order formula is that of OpenAttention, on the same selected tokens. The table includes two more models, SmolLM2-1.7B \citep{smollm2} and H2O-Danube2-1.8B \citep{danube2024}. On SmolLM2, Quest is clearly better. In this model every query head has its own keys, and in the time that our method needs there, Quest can read 40--84\% of all far tokens. On the other two models our KL divergence is lower. On Danube2, however, this is of little use, because with $K=256$ our attention layer is slower than dense attention there. With one sequence at a time and $K=256$, our attention layer is slower than the dense one at this length on these three models and on Qwen3-4B, and a whole step is slower on all models of \Cref{tab:speed}.

\begin{table}[!htb]
\centering\small
\begin{tabular}{lllrrrr}
\toprule
model & text & $K$ & speed vs dense & plain top-$K$ & Quest & first-order formula \\
\midrule
SmolLM2-1.7B & books & 128 & 1.76$\times$ & 1.58 & \textbf{0.10} & 1.90 \\
 & books & 256 & 1.58$\times$ & 3.28 & \textbf{0.16} & 3.06 \\
 & articles & 128 & 1.76$\times$ & 2.45 & \textbf{0.18} & 2.14 \\
 & articles & 256 & 1.58$\times$ & 4.79 & \textbf{0.30} & 3.30 \\
 & code & 128 & 1.76$\times$ & 1.39 & \textbf{0.10} & 1.86 \\
 & code & 256 & 1.58$\times$ & 2.45 & \textbf{0.14} & 2.41 \\
Qwen3-1.7B & books & 128 & 2.02$\times$ & 4.87 & 4.08 & 3.23 \\
 & books & 256 & 1.68$\times$ & 8.05 & 7.38 & 4.44 \\
 & articles & 128 & 2.02$\times$ & 3.88 & 3.29 & 2.75 \\
 & articles & 256 & 1.68$\times$ & 7.35 & 6.57 & 4.26 \\
 & code & 128 & 2.02$\times$ & 1.57 & 1.62 & 1.60 \\
 & code & 256 & 1.68$\times$ & 3.00 & 3.56 & 2.22 \\
H2O-Danube2-1.8B & books & 128 & 1.05$\times$ & 4.76 & 3.20 & 3.27 \\
 & books & 256 & 0.88$\times$ & 6.47 & 3.48 & 3.60 \\
 & articles & 128 & 1.05$\times$ & 5.10 & 7.05 & 3.36 \\
 & articles & 256 & 0.88$\times$ & 8.18 & 9.28 & 4.37 \\
 & code & 128 & 1.05$\times$ & 3.67 & 4.14 & 2.74 \\
 & code & 256 & 0.88$\times$ & 5.57 & 5.54 & 3.20 \\
\bottomrule
\end{tabular}
\caption{\textbf{Short contexts} (8,000 tokens, four sequences at a time, low-rank form). Speed of the attention layer relative to dense attention, and KL divergence of the competitor divided by ours; bold: the competitor is better. Eight test documents per row.}
\label{tab:short}
\end{table}

\subsection{Speed of complete models}

\Cref{tab:speed} gives the decoding speeds of \Cref{fig:speed}, together with our method at $K=512$ and Quest with 4,096 tokens.

\begin{table}[!htb]
\centering\small
\begin{tabular}{@{}lrrrrr@{}}
\toprule
model & context & dense & ours, $K=256$ & ours, $K=512$ & Quest, 4,096 tokens \\
\midrule
Qwen3-1.7B & 8k & 124.4 & 119.4 (0.96$\times$) & 114.1 (0.92$\times$) & 119.2 (0.96$\times$) \\
 & 16k & 108.4 & 114.0 (1.05$\times$) & 108.9 (1.00$\times$) & 115.3 (1.06$\times$) \\
 & 32k & 86.7 & 111.9 (1.29$\times$) & 106.9 (1.23$\times$) & 113.4 (1.31$\times$) \\
 & 64k & 63.7 & 105.4 (1.66$\times$) & 100.9 (1.59$\times$) & 108.3 (1.70$\times$) \\
 & 128k & 41.4 & 94.7 (2.29$\times$) & 91.0 (2.20$\times$) & 101.1 (2.44$\times$) \\
Qwen3-4B & 8k & 63.2 & 59.4 (0.94$\times$) & 57.4 (0.91$\times$) & 58.4 (0.92$\times$) \\
 & 16k & 57.5 & 57.3 (1.00$\times$) & 55.2 (0.96$\times$) & 55.9 (0.97$\times$) \\
 & 32k & 49.2 & 55.7 (1.13$\times$) & 53.5 (1.09$\times$) & 55.1 (1.12$\times$) \\
 & 64k & 38.7 & 51.2 (1.32$\times$) & 49.3 (1.28$\times$) & 52.3 (1.35$\times$) \\
Qwen3-8B & 8k & 40.9 & 39.2 (0.96$\times$) & 38.4 (0.94$\times$) & 38.9 (0.95$\times$) \\
 & 16k & 39.0 & 38.9 (1.00$\times$) & 37.9 (0.97$\times$) & 38.3 (0.98$\times$) \\
 & 32k & 34.5 & 37.6 (1.09$\times$) & 36.6 (1.06$\times$) & 37.0 (1.07$\times$) \\
Granite-3.3-2B & 8k & 98.3 & 84.9 (0.86$\times$) & 81.7 (0.83$\times$) & 91.2 (0.93$\times$) \\
 & 16k & 92.4 & 83.1 (0.90$\times$) & 79.6 (0.86$\times$) & 89.7 (0.97$\times$) \\
 & 32k & 80.1 & 77.0 (0.96$\times$) & 73.8 (0.92$\times$) & 84.9 (1.06$\times$) \\
 & 64k & 63.1 & 68.7 (1.09$\times$) & 66.0 (1.05$\times$) & 80.9 (1.28$\times$) \\
 & 128k & 45.5 & 56.1 (1.23$\times$) & 54.2 (1.19$\times$) & 74.3 (1.63$\times$) \\
\bottomrule
\end{tabular}
\caption{\textbf{Decoding speed of complete models} in tokens per second (one sequence at a time, 16-bit weights, one CUDA graph per step, random keys and values). In brackets: speed relative to dense attention. Missing lengths do not fit into the memory of the card.}
\label{tab:speed}
\end{table}

\FloatBarrier
\section{RULER in full}\label{app:ruler}

\paragraph{Protocol} We generate the prompts with the scripts of RULER \citep{ruler2024} and judge the answers with its rules: 13 tasks with 50 prompts each. Its measure is the share of the requested items that the answer contains; we call it accuracy, because ``score'' has another meaning in this paper. The text before the final question is processed once with dense attention and kept, like a document that a user has loaded. The question and the answer are then decoded with the sparse method. Decoding is greedy. It stops at the end-of-text token, at the length limit of the task, or when the answer contains everything that was asked for. The directions of the index come from books, as in the main tests, and nothing was calibrated on these prompts.

\paragraph{Measures} Besides the accuracy we compare each answer with the answer of the dense model. The KL divergence is measured along the dense model's answer. Its size varies strongly between prompts: when a method finds another number than the dense model, it is 0.2 to 0.4 on average, and otherwise near 0.01. To compare two methods we therefore take the ratio on every prompt and average it geometrically, with equal weight for every task. We call this the \emph{typical ratio}, and say that a method has, for example, three times our typical KL divergence.

\begin{table}[!htb]
\centering\small
\resizebox{\linewidth}{!}{\begin{tabular}{@{}lrrrrrrlrr@{}}
\toprule
method & \us{} per layer & finding & tracing & counting & questions & all 13 & vs dense & same answer & KL \\
\midrule
dense attention & 170.4 & 92.4 & 96.8 & 73.6 & 51.0 & 83.5 & -- & -- & -- \\
plain top-$K$, $K=256$ & 95.9 & 87.6 & 95.6 & 66.1 & 51.0 & 79.3 & $-$4.2 {\scriptsize[$-$6.1, $-$2.4]} & 52\% & 0.0493 \\
\textbf{tail token (ours)}, $K=256$ & 102.8 & 89.1 & 95.2 & 67.6 & 51.0 & 80.4 & $-$3.1 {\scriptsize[$-$4.5, $-$1.7]} & 67\% & 0.0122 \\
plain top-$K$, $K=512$ & 115.7 & 89.8 & 95.2 & 71.9 & 47.0 & 80.8 & $-$2.6 {\scriptsize[$-$4.4, $-$1.0]} & 58\% & 0.0291 \\
\textbf{tail token (ours)}, $K=512$ & 123.8 & 90.8 & 94.8 & 72.4 & 51.0 & 82.2 & $-$1.3 {\scriptsize[$-$2.6, $-$0.1]} & 73\% & 0.0078 \\
formula of Treecode Attention, $K=256$ & 102.8 & 88.9 & 94.4 & 63.5 & 48.0 & 79.2 & $-$4.3 {\scriptsize[$-$6.0, $-$2.7]} & 62\% & 0.0204 \\
formula of RetroInferV2, $K=256$ & 101.7 & 89.2 & 93.6 & 62.5 & 49.0 & 79.2 & $-$4.2 {\scriptsize[$-$5.9, $-$2.6]} & 62\% & 0.0249 \\
Quest, 2,048 tokens & 79.9 & 79.7 & 96.0 & 63.8 & 42.0 & 72.7 & $-$10.8 {\scriptsize[$-$12.9, $-$8.7]} & 52\% & 0.1211 \\
Quest, 4,096 tokens & 117.6 & 87.3 & 95.6 & 66.1 & 45.0 & 78.2 & $-$5.3 {\scriptsize[$-$7.0, $-$3.6]} & 62\% & 0.0379 \\
Quest, 8,192 tokens & 188.2 & 90.5 & 96.4 & 71.2 & 48.0 & 81.4 & $-$2.0 {\scriptsize[$-$3.5, $-$0.5]} & 68\% & 0.0108 \\
\bottomrule
\end{tabular}}
\caption{\textbf{RULER on Qwen3-4B with 32,000 tokens.} Average accuracy for finding facts (8 tasks), following variables (1), counting words (2) and answering questions (2), and over all 13 tasks. ``Vs dense'': difference to dense attention with a 95\% interval. ``Same answer'': share of prompts with exactly the dense model's answer. KL divergence along the dense model's answer. The formula of RetroInferV2 was run with the sums of the low-rank form (\Cref{app:lowrank}); with exact statistics its KL divergence would probably be a little smaller.}
\label{tab:rulerq}
\end{table}

\begin{table}[!htb]
\centering\small
\resizebox{\linewidth}{!}{\begin{tabular}{@{}lrrrrrrlrr@{}}
\toprule
method & \us{} per layer & finding & tracing & counting & questions & all 13 & vs dense & same answer & KL \\
\midrule
dense attention & 165.6 & 84.0 & 92.4 & 25.2 & 35.0 & 68.1 & -- & -- & -- \\
plain top-$K$, $K=256$ & 127.9 & 71.8 & 87.2 & 15.6 & 33.0 & 58.4 & $-$9.7 {\scriptsize[$-$12.1, $-$7.2]} & 46\% & 0.0338 \\
\textbf{tail token (ours)}, $K=256$ & 134.1 & 81.0 & 93.2 & 16.9 & 33.0 & 64.7 & $-$3.4 {\scriptsize[$-$5.2, $-$1.5]} & 64\% & 0.0068 \\
plain top-$K$, $K=512$ & 143.7 & 72.8 & 89.6 & 18.2 & 34.0 & 59.7 & $-$8.3 {\scriptsize[$-$10.7, $-$5.9]} & 51\% & 0.0247 \\
\textbf{tail token (ours)}, $K=512$ & 149.0 & 80.6 & 90.8 & 17.9 & 33.0 & 64.4 & $-$3.6 {\scriptsize[$-$5.3, $-$2.0]} & 70\% & 0.0039 \\
formula of Treecode Attention, $K=256$ & 134.1 & 81.2 & 92.8 & 15.9 & 30.0 & 64.2 & $-$3.9 {\scriptsize[$-$6.0, $-$1.7]} & 53\% & 0.0138 \\
formula of RetroInferV2, $K=256$ & 134.1 & 77.3 & 94.0 & 14.8 & 31.0 & 61.8 & $-$6.2 {\scriptsize[$-$8.5, $-$3.9]} & 51\% & 0.0196 \\
Quest, 8,192 tokens & 119.2 & 68.5 & 89.6 & 16.6 & 34.0 & 56.8 & $-$11.2 {\scriptsize[$-$13.8, $-$8.7]} & 45\% & 0.0797 \\
Quest, 16,384 tokens & 186.1 & 79.5 & 90.4 & 23.4 & 38.0 & 65.3 & $-$2.7 {\scriptsize[$-$4.7, $-$0.6]} & 56\% & 0.0271 \\
\bottomrule
\end{tabular}}
\caption{\textbf{RULER on Granite-3.3-2B with 64,000 tokens.} Columns as in \Cref{tab:rulerq}.}
\label{tab:rulerg}
\end{table}

\paragraph{Results} The typical KL divergence of plain top-$K$ is 4.2 times ours on Qwen3-4B and 5.5 times on Granite, on the same selected tokens with $K=256$. In the same time, that of Quest is 3.3 and 4.4 times ours.

\begin{table}[!htb]
\centering\small
\resizebox{\linewidth}{!}{\begin{tabular}{@{}lrrrrrrrrrrrrr@{}}
\toprule
method & S1 & S2 & S3 & MK1 & MK2 & MK3 & MV & MQ & VT & CW & FW & QA1 & QA2 \\
\midrule
\multicolumn{14}{@{}l}{\emph{Qwen3-4B, 32,000 tokens}} \\
dense attention & 100 & 100 & 100 & 88 & 94 & 82 & 82 & 93 & 97 & 57 & 91 & 54 & 48 \\
plain top-$K$, $K=256$ & 100 & 100 & 100 & 88 & 94 & 46 & 80 & 93 & 96 & 52 & 81 & 60 & 42 \\
\textbf{tail token (ours)}, $K=256$ & 100 & 100 & 100 & 90 & 92 & 62 & 75 & 94 & 95 & 51 & 84 & 54 & 48 \\
plain top-$K$, $K=512$ & 100 & 100 & 100 & 86 & 96 & 64 & 80 & 93 & 95 & 56 & 88 & 52 & 42 \\
\textbf{tail token (ours)}, $K=512$ & 100 & 100 & 100 & 90 & 92 & 70 & 82 & 93 & 95 & 57 & 87 & 54 & 48 \\
formula of Treecode Attention, $K=256$ & 100 & 100 & 100 & 86 & 90 & 60 & 85 & 91 & 94 & 42 & 85 & 50 & 46 \\
formula of RetroInferV2, $K=256$ & 100 & 100 & 100 & 90 & 88 & 64 & 80 & 92 & 94 & 44 & 81 & 50 & 48 \\
Quest, 2,048 tokens & 100 & 100 & 100 & 74 & 76 & 16 & 82 & 90 & 96 & 42 & 86 & 44 & 40 \\
Quest, 4,096 tokens & 100 & 100 & 100 & 82 & 94 & 46 & 83 & 94 & 96 & 46 & 86 & 48 & 42 \\
Quest, 8,192 tokens & 100 & 100 & 100 & 88 & 94 & 68 & 83 & 92 & 96 & 53 & 89 & 52 & 44 \\
\addlinespace
\multicolumn{14}{@{}l}{\emph{Granite-3.3-2B, 64,000 tokens}} \\
dense attention & 100 & 100 & 100 & 92 & 80 & 68 & 61 & 71 & 92 & 0 & 50 & 36 & 34 \\
plain top-$K$, $K=256$ & 100 & 98 & 100 & 84 & 72 & 62 & 14 & 45 & 87 & 1 & 31 & 32 & 34 \\
\textbf{tail token (ours)}, $K=256$ & 100 & 100 & 100 & 94 & 76 & 60 & 45 & 73 & 93 & 0 & 33 & 38 & 28 \\
plain top-$K$, $K=512$ & 100 & 98 & 100 & 86 & 72 & 60 & 17 & 50 & 90 & 0 & 36 & 34 & 34 \\
\textbf{tail token (ours)}, $K=512$ & 100 & 100 & 100 & 94 & 74 & 64 & 45 & 68 & 91 & 0 & 35 & 38 & 28 \\
formula of Treecode Attention, $K=256$ & 100 & 100 & 100 & 94 & 72 & 68 & 45 & 71 & 93 & 0 & 31 & 34 & 26 \\
formula of RetroInferV2, $K=256$ & 100 & 98 & 100 & 92 & 74 & 70 & 25 & 60 & 94 & 0 & 29 & 30 & 32 \\
Quest, 8,192 tokens & 100 & 90 & 100 & 86 & 46 & 16 & 53 & 57 & 90 & 1 & 33 & 40 & 28 \\
Quest, 16,384 tokens & 100 & 98 & 100 & 92 & 64 & 48 & 62 & 73 & 90 & 1 & 46 & 38 & 38 \\
\bottomrule
\end{tabular}}
\caption{\textbf{Accuracy on every task.} S1--S3: find one fact. MK: one of several keys. MV: several values for one key. MQ: several questions. VT: follow variables. CW, FW: common and frequent words. QA: two question-answering tasks.}
\label{tab:rulertasks}
\end{table}

\paragraph{Where the gain of Granite comes from} About 73\% of the gain at $K=256$ comes from two tasks in which several facts have to be found (MV and MQ in \Cref{tab:rulertasks}). Over the other eleven tasks the gain is $+$2.0 points [$-$0.5, 4.7].

\paragraph{Prompt by prompt} On Qwen3-4B with $K=256$, 137 of the 650 answers differ from the dense model's answer with plain top-$K$ and become identical to it with the tail token; 39 go the other way. On Granite these numbers are 142 and 28.

\FloatBarrier
\section{Many-shot classification in full}\label{app:icl}

We use the five classification tasks of the in-context learning part of HELMET \citep{helmet2024} in its format: TREC coarse and fine \citep{trec2002}, NLU \citep{nlu2019}, BANKING77 \citep{banking2020} and CLINC150 \citep{clinc2019}. The class labels are replaced by random numbers, so the model has to learn them from the examples. A context holds as many examples as fit into about 32,500 tokens, between 1,679 and 2,296, balanced over the classes. The context is processed once with dense attention and kept. Then 50 questions are asked one after the other, each as a new continuation of the same context, and the question and its answer are decoded with the sparse method. An answer is right if the model writes the right label. There are eight contexts per task and 2,000 questions in all. The intervals come from a bootstrap that resamples the contexts, and the questions within them.

\begin{table}[!htb]
\centering\small
\resizebox{\linewidth}{!}{\begin{tabular}{lrrrrrrrrrrr}
\toprule
method & $K$ & \us{} per layer & accuracy & TREC coarse & TREC fine & NLU & B77 & C150 & nll & KL & same answer \\
\midrule
dense attention &  & 170.1 & 73.2 & 73.0 & 49.5 & 77.0 & 79.2 & 87.2 & 0.902 & 0.0000 & 100.0 \\
\addlinespace
plain top-$K$ & 64 & 80.4 & 62.4 & 74.0 & 38.0 & 59.8 & 67.5 & 72.8 & 1.392 & 0.1733 & 69.1 \\
\textbf{tail token (ours)} & 64 & 87.8 & 72.0 & 77.5 & 44.0 & 75.2 & 78.8 & 84.2 & 0.974 & 0.0636 & 82.5 \\
directions from the prompt: plain top-$K$ & 64 & 80.4 & 63.8 & 74.2 & 43.8 & 63.2 & 67.8 & 69.8 & 1.257 & 0.1354 & 72.5 \\
directions from the prompt: tail token & 64 & 87.8 & 74.1 & 78.5 & 52.0 & 75.8 & 77.0 & 87.0 & 0.894 & 0.0221 & 90.1 \\
TailM, fitted to each context & 64 & 87.8 & 73.3 & 78.8 & 46.8 & 75.0 & 80.5 & 85.2 & 0.928 & 0.0569 & 84.2 \\
\addlinespace
plain top-$K$ & 256 & 96.5 & 67.4 & 71.2 & 43.5 & 68.5 & 75.0 & 78.8 & 1.141 & 0.0904 & 80.1 \\
\textbf{tail token (ours)} & 256 & 104.0 & 73.9 & 77.2 & 49.8 & 76.5 & 79.0 & 87.0 & 0.877 & 0.0167 & 91.5 \\
directions from the prompt: plain top-$K$ & 256 & 96.5 & 67.6 & 69.0 & 46.0 & 68.5 & 75.0 & 79.5 & 1.107 & 0.0808 & 80.5 \\
directions from the prompt: tail token & 256 & 104.0 & 74.0 & 76.2 & 51.0 & 77.0 & 78.8 & 86.8 & 0.872 & 0.0067 & 94.8 \\
TailM, fitted to each context & 256 & 104.0 & 74.3 & 77.2 & 50.2 & 76.8 & 81.2 & 86.0 & 0.864 & 0.0183 & 91.6 \\
\addlinespace
Quest, 2,048 tokens &  & 79.0 & 71.2 & 76.2 & 48.2 & 72.2 & 76.8 & 82.2 & 1.016 & 0.0596 & 82.5 \\
Quest, 4,096 tokens &  & 116.1 & 72.3 & 74.8 & 49.2 & 74.8 & 77.5 & 85.0 & 0.938 & 0.0288 & 87.9 \\
\bottomrule
\end{tabular}}
\caption{\textbf{Many-shot classification} (Qwen3-4B, 2,000 questions). Accuracy in \%, on average and for each task; negative log-likelihood of the right label (nll) and KL divergence along it, both with the blank line that follows the label; share of answers that are identical to those of the dense model. B77: BANKING77, C150: CLINC150. The times are from a separate session. For TailM we count the time of our tail token; its fit to each context is not included.}
\label{tab:icl}
\end{table}

\Cref{tab:icl} gives all results. At the same decoding time, the tail token is level with Quest at $K=64$ (accuracy $+$0.5 points, [$-$1.6, $+$2.7]) and ahead at $K=256$ ($+$2.0 points, [$+$0.3, $+$3.7]).

Two entries need an explanation. \emph{TailM, fitted to each context}, follows its authors: a factor for the weight and a linear map for the value are fitted for each key--value head, on the queries of the context itself. It answers slightly more questions correctly than the tail token (1.3 and 0.4 points), but the fit takes about 35 seconds per context in our implementation, against about 10 seconds for processing the context exactly. \emph{Directions from the prompt} replaces the calibrated directions of our index by a mixture with directions computed from the prompt's own queries and keys. The calibration text here is books, which look very different from these prompts. The two parts of the mixture have the same weight. With it, the typical KL divergence of our method (a geometric mean over the questions, as in \Cref{app:ruler}) falls by another factor of 3.22 at $K=64$ and 2.30 at $K=256$. The directions are computed once, in about ten seconds per context in our unoptimized code. On books, where the calibration text is of the right kind, they do not help.

\FloatBarrier
\section{What did not work}\label{app:negative}

We tried several other ideas before and after the method of this paper. We list them here because they may save others some time.
\begin{itemize}
\item \emph{One copy of the matrices per query head.} The earliest version kept full $d\times d$ matrices for every query head and used the statistics of the skipped tokens. Counted in operations, this was not worth its cost at small budgets. With the same number of operations, plain top-$K$ or the best published formula was better in 5 of 6 settings at $K=32$. At $K=128$ our version was better in all 6.
\item \emph{Modeling the curvature of the value.} The tokens that were read show how the values bend away from the straight line. Using them to correct the tail token divided the KL divergence by 2.6 to 3.4 on SmolLM2, but made Qwen3 worse on books, in 8 of 8 documents. In several layers of Qwen3 the strongest tokens do not tell much about the tokens just below the cut. Safer versions removed most of the harm, but the gain was then not worth the extra computation.
\item \emph{Sampling some of the skipped tokens.} We drew a few skipped tokens at random and combined them with our formulas. On Qwen3 it was better to spend the same reads on more top-$K$ tokens. With the same number of reads, an estimate from samples alone was worse than our formulas in 28 of 30 settings.
\item \emph{Clusters.} Keeping statistics for 16 to 96 clusters of keys with diagonal variances gave very large errors on single documents.
\item \emph{Statistics around a typical query.} Weighting the statistics by a typical query of the head, or mixing two such statistics, lowered the KL divergence on the same selected tokens, but never enough to pay for the second pair of matrices (0 of 18 settings). Similar ideas have been published \citep{muse2025,moma2026}.
\end{itemize}

\FloatBarrier
\section{Constants of every method}\label{app:knobs}

\Cref{tab:knobs} lists every constant of every method and says how it was chosen.

\begin{table}[!htb]
\centering\footnotesize
\begin{tabular}{@{}p{3.6cm}p{4.7cm}p{6.6cm}@{}}
\toprule
method & constants & how they were set \\
\midrule
all methods & the first 4 tokens and the last 512 are always read & usual choice, not tuned \\
tail token & none & -- \\
index (ours and plain top-$K$) & $d/8$ numbers per short key ($d/4$ on Granite), blocks of 1,024 tokens, $4\times K$ candidates, four times the fair share of a block & fixed in advance and the same with and without the tail token; directions from four calibration documents \\
Quest & pages of 16 tokens; several budgets & page size of its paper; budgets chosen so that they enclose our time \\
published formulas & none, except the cap of 1.5 (Treecode Attention) and one constant per head (Iceberg) & the cap is that of the paper; Iceberg's constants are fitted by its rule on four development books, separately for each $K$ \\
TailM & one factor and one linear map for each key--value head & fitted to every context with 4,096 of its own queries, as its authors do \\
RESA & weight of its prior & lowest KL divergence on two development books, separately on Quest and on our index, over nine values from $10^{-6}$ to $1$ \\
low-rank form of the tail token & $8+8$ directions and one ratio per head & \Cref{prop:probes} on four calibration documents; the number 8 by inspection of development results \\
extension to 64,000 tokens (Qwen3-1.7B) & YaRN with factor 2 & by inspection of development results; dense attention uses the same factor \\
\bottomrule
\end{tabular}
\caption{\textbf{Every constant and how it was set.}}
\label{tab:knobs}
\end{table}

\end{document}